\ifdefined\pdfminorversion\pdfminorversion=7\relax\fi
\PassOptionsToPackage{table}{xcolor}
\RequirePackage{fix-cm}
\PassOptionsToPackage{hyperfootnotes=false}{hyperref}
\documentclass[letterpaper]{article}
\usepackage{scope-preprint}
\newcommand{\papertitle}{Situating Memory for Embodied Navigation}
\title{\papertitle}
\hypersetup{
  pdftitle={\papertitle},
  pdfauthor={Zhaocheng Li, Mingjian Gao, Zhenying Zhang, Yuqian Yuan, Haoyang Huang, Juncheng Li, Siliang Tang, Yueting Zhuang, Wenqiao Zhang, Yingjie NIU, Chao Li},
  pdfsubject={SCOPE and Experience Skeleton Memory for embodied navigation}
}
\newcommand{\papername}[2]{\mbox{\sffamily\bfseries\fontsize{10.4}{12}\selectfont #1{\color{scoperole}\textsuperscript{#2}}}}
\newcommand{\scopeauthors}{%
  \makebox[\linewidth]{%
    \papername{Zhaocheng Li}{1,2,*}\hfill
    \papername{Mingjian Gao}{1,2,*}\hfill
    \papername{Zhenying Zhang}{2}\hfill
    \papername{Yuqian Yuan}{2}\hfill
    \papername{Haoyang Huang}{1,3,*}}\\[2pt]
  \makebox[\linewidth]{%
    \papername{Juncheng Li}{2}\hfill
    \papername{Siliang Tang}{2}\hfill
    \papername{Yueting Zhuang}{2}\hfill
    \papername{Wenqiao Zhang}{2,\textdaggerdbl}\hfill
    \papername{Yingjie NIU}{1,4,\textdaggerdbl,\textdagger}\hfill
    \papername{Chao Li}{1,\textdaggerdbl}}\\[5pt]
  \makebox[\linewidth]{\sffamily\fontsize{9.2}{11}\selectfont
    \textsuperscript{1}\,DEEP Robotics\hfill
    \textsuperscript{2}\,Zhejiang University\hfill
    \textsuperscript{3}\,University of California, San Diego\hfill
    \textsuperscript{4}\,The Chinese University of Hong Kong}%
}
\newcommand{\authorroles}{%
  \textsuperscript{\textdaggerdbl}\,Corresponding authors\qquad
  \textsuperscript{\textdagger}\,Project lead\qquad
  \textsuperscript{*}\,Work done during an internship at DEEP Robotics}

\begin{document}
\thispagestyle{plain}
\begingroup
\setlength{\parskip}{0pt}
\noindent
\makebox[\linewidth][l]{%
  \includegraphics[height=22pt]{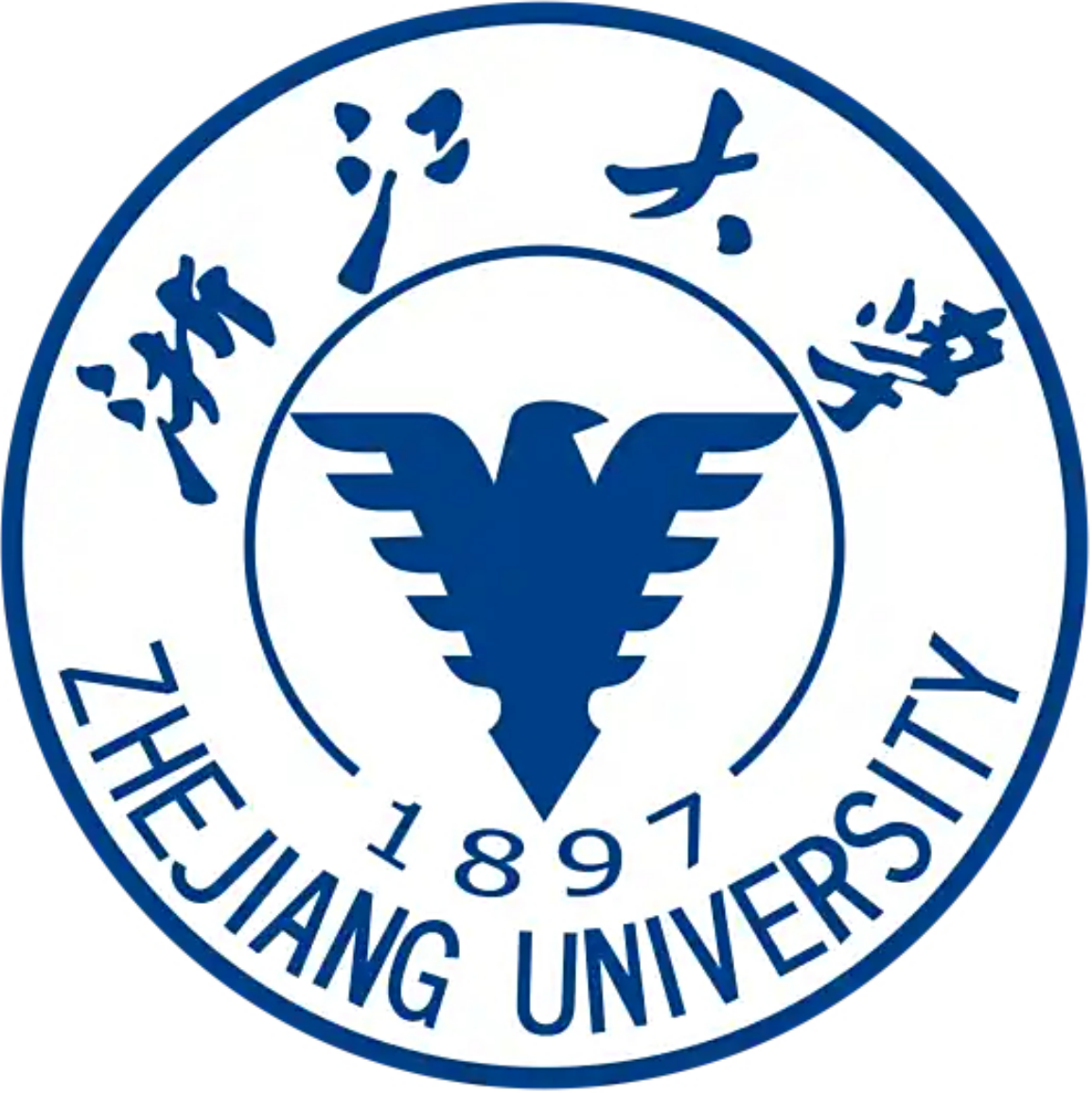}\hspace{7pt}%
  \raisebox{-1.3pt}[22pt][0pt]{\includegraphics[height=24.6pt]{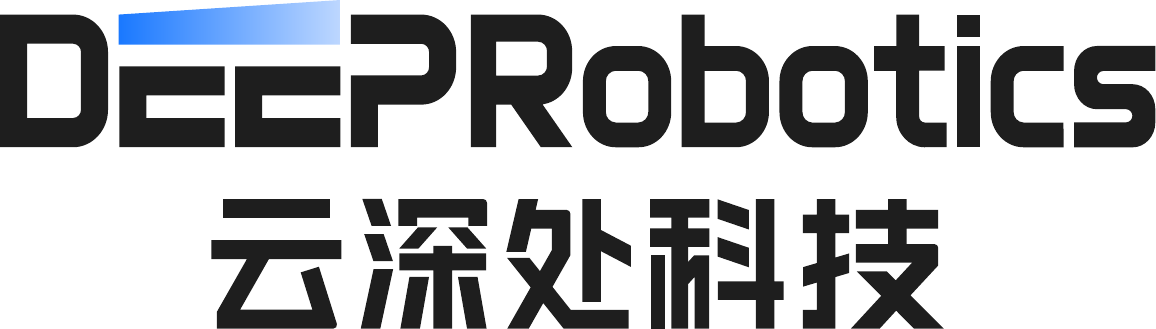}}%
  \hfill
  \raisebox{7pt}{\sffamily\bfseries\fontsize{10}{11}\selectfont\color{scoperole}\textls[55]{ICLR 2027}}%
  \hspace{10pt}\raisebox{3pt}{\textcolor{scopeline}{\rule{.65pt}{16pt}}}\hspace{10pt}%
  \includegraphics[height=22pt]{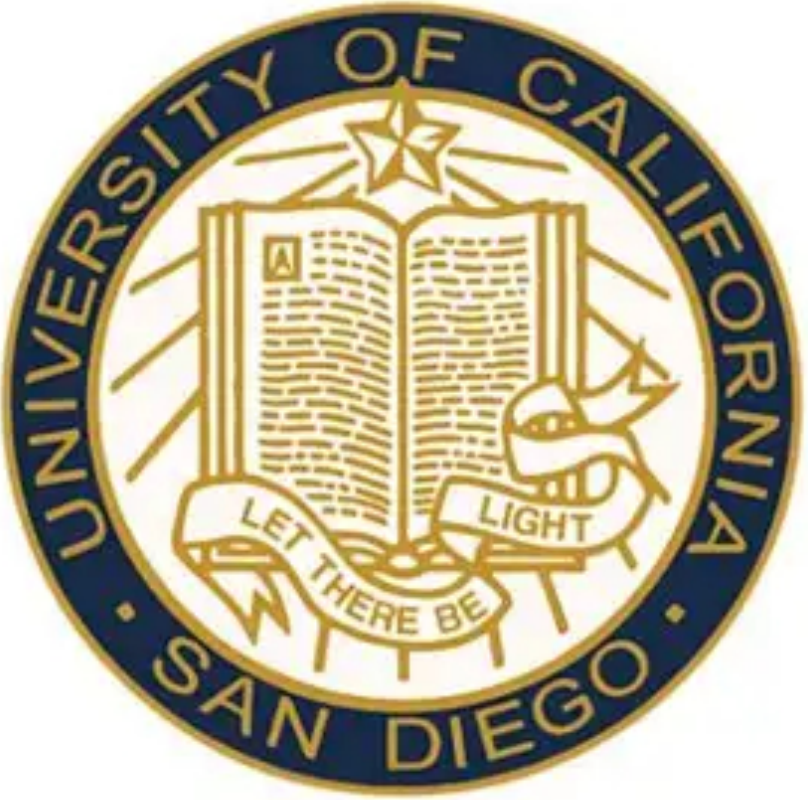}\hspace{7pt}%
  \includegraphics[height=22pt]{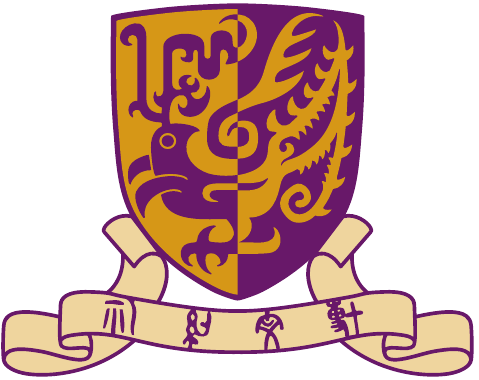}%
}\par
\vspace{6pt}
\begin{tcolorbox}[colback=scopewash,colframe=scopewash,arc=7pt,boxrule=0pt,
  boxsep=0pt,left=14pt,right=14pt,top=11pt,bottom=12pt,before skip=0pt,after skip=0pt]
{\sffamily\bfseries\fontsize{22.5}{25}\selectfont\color{scopeink}\papertitle\par}
\vspace{7pt}
{\sffamily\color{scopeink}\scopeauthors\par}
\vspace{3pt}
{\sffamily\fontsize{9.2}{11}\selectfont\color{scoperole}\authorroles\par\vspace{1pt}Accepted at ICLR 2027. This arXiv version adds the spatial cue experiments (\cref{sec:cue-design,sec:exit-cues,sec:cue-policies}).\par}
\vspace{7pt}
{\color{scopeline}\hrule height 0.45pt}
\vspace{7pt}
\begin{abstract}
A navigation agent can remember that the microwave is in the kitchen, correctly report that it stands in the hallway, and still take the opening back into the bedroom it has just left.
When a memory-equipped agent fails, does it lack knowledge or fail to use it?
We introduce \textbf{SCOPE} (Situated Correspondence for Past Experience) to answer this question across 128 tasks in 64 indoor scenes.
We vary scene and episode memory with the policy and execution fixed, then supply ground-truth scene knowledge.
\par\smallskip
The agent still fails on 35 tasks.
Comparing each failure with the agent's records and independent scene evidence, we trace \mbox{\textbf{24 of the 35}} to errors in locating itself or the goal, or in matching remembered places to the current view.
A single targeted correction at the diagnosed decision completes \textbf{15} of the 35 failed tasks, compared with \textbf{5} under matched sham interventions.
Ground-truth exit cues at every decision add 19 completions over two runs and make routes more direct even on tasks completed either way.
The diagnosis motivates Experience Skeleton Memory (ESM), which helps the agent recognize the way it came.
With the same geometric inputs as Mem2Ego, ESM has 13 localization or matching failures, versus 29 for Mem2Ego. On a physical robot, it completes 12 of 20 tasks, versus 8 with structured episode memory, including a return to the office the robot started from.
\end{abstract}

\end{tcolorbox}
\endgroup
\vfill
\noindent
\begin{minipage}{\linewidth}
  \captionsetup{hypcap=false}
  \centering
  \includegraphics[width=\linewidth]{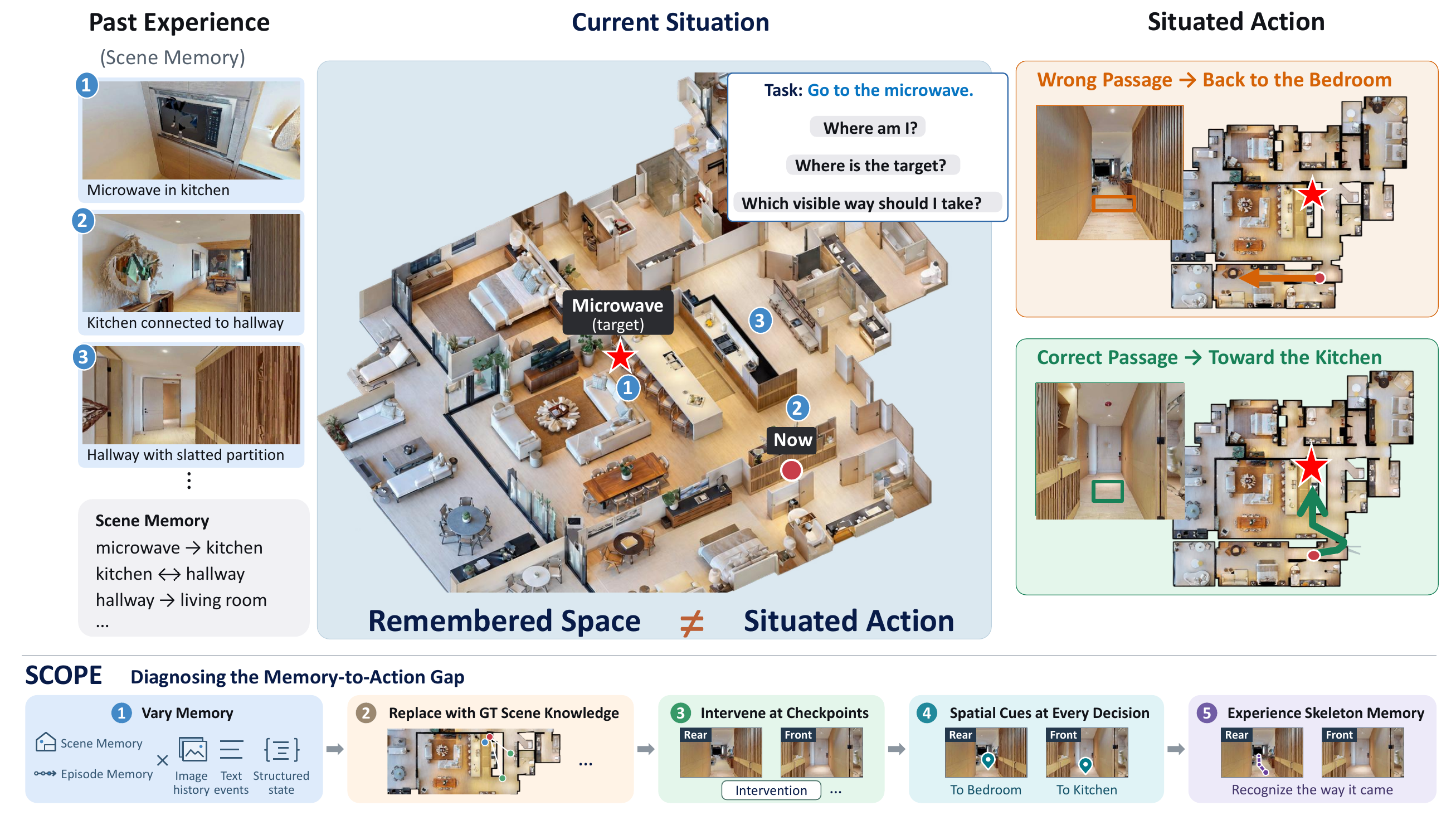}
  \captionof{figure}{\textbf{Which way leads to the kitchen?}
  The agent knows the kitchen is off the hallway, yet takes the wide opening back to the bedroom it came from (orange) instead of the way toward the microwave (green). SCOPE varies what the agent remembers, corrects diagnosed decisions, supplies spatial cues at every decision, and uses the diagnosis to design a memory that helps the agent recognize the way it came.}
  \label{fig:teaser}
\end{minipage}\par

\clearpage
\section{Introduction}
\label{sec:introduction}

An agent searching for a microwave starts in a bedroom and steps into the
hallway. It correctly reports that it is in the hallway and that the
microwave is in the kitchen. It then takes the wide opening behind it,
believing it leads to the dining area, and walks back into the bedroom it
has just left (\cref{fig:teaser}). The agent had just come through that
opening. Remembering this would have ruled the opening out, yet the agent
did not connect its own route to the opening in view. Knowing how rooms
connect does not tell the agent which visible passage corresponds to the
route it remembers.

Embodied agents retain such knowledge in visual histories, semantic maps,
and structured representations of the environment
\citep{wani2020multion,huang2023visual,liu2024volumetric,werby2024hierarchical}.
FindingDory evaluates recall and reasoning over past experience in embodied
navigation \citep{yadav2025findingdory}, and Mem2Ego projects cues from
global memory into the agent's current view \citep{zhang2025mem2ego}. When
a memory-equipped agent fails, is the relevant knowledge missing, or does
the agent fail to use knowledge it already has? Success rates cannot tell
these apart. An incomplete scene description, a wrong belief about the
current location, and a mistaken match between a remembered place and a
visible passage all end in the same failed episode. Separating them
requires changing the knowledge the agent receives and examining the
decisions it makes along the way.

We introduce \textbf{SCOPE} (Situated Correspondence for Past Experience)
to make this separation. We evaluate 128 tasks
in 64 HM3D scenes, covering direct navigation, target disambiguation,
search and collection, and multi-stage navigation. We distinguish scene
memory, acquired before the task and fixed during execution, from episode
memory, maintained online from observations and interactions. We vary these
memories while keeping the task, start pose, policy, visual grounding,
executor, and decision budget fixed. We then replace scene memory with
ground-truth (GT) scene knowledge. GT knowledge tells the agent which rooms
connect and what they contain; the agent still has to locate itself and
match remembered places to its current view.

A text summary of a pre-task walkthrough raises success from 42.19\% to
65.63\%. With GT scene knowledge and structured episode memory, the agent
still fails on 35 of 128 tasks. We compare each failed trajectory with its
observations, memory, recorded decisions, and independent scene evidence.
In 24 of the 35 failures, the agent misidentifies its own location or the
goal's, or matches a remembered place to the wrong passage in view; this
last error is the most common, with 12 cases. Resuming each failed episode
from the diagnosed decision with a single targeted correction completes 15
tasks, compared with 5 under matched sham interventions. Matching errors,
however, tend to recur at later junctions.

We therefore supply spatial cues, computed from ground truth, at every
decision. Telling the agent which
room it is in leaves the number of completions unchanged. Adding exit cues,
which show where each exit leads, raises completions by 19 across two runs of the 128 tasks. On
tasks the agent completes in every run under both conditions, its routes
also become more direct, with mean SPL rising from 0.801 to 0.871. The
stronger policy Sol gains little in success rate from the full set of cues
but takes shorter routes with them.

In the hallway, the agent had evidence of its own: it had just walked out
of the bedroom. \textbf{Experience Skeleton Memory (ESM)} helps the agent
recognize the way it came. It attaches each decision to the position where
the agent made it, lets the agent revise earlier judgments of where it was,
and projects the traveled route into the current views. After its design
is frozen, ESM completes 105 of 128 tasks, compared with 90 under GT\_JOINT,
whose memory uses no pose, and 48 versus 40 of 64 tasks in 32 new scenes.
In the same evaluation, with the same pose, depth, and camera inputs as our
re-implementation of Mem2Ego, ESM has 13 failures in localization or in
matching memory to the view, versus 29 for Mem2Ego. On a physical robot, ESM
completes 12 of 20 tasks, compared with 8, and returns to the office the
robot started from where the baseline enters a different one.

Our contributions are:
\begin{itemize}
    \item \textbf{A protocol} that measures how much better scene knowledge
    helps and diagnoses the failures that remain once that knowledge is
    given, by varying memory, substituting GT scene knowledge, and testing
    diagnosed errors with matched checkpoint interventions.
    \item \textbf{Findings} that an agent with accurate scene knowledge fails
    mainly in relating memory to its current situation, by matching
    remembered places to the wrong passage or misjudging where it is; that a single correction helps, while cues at every decision
    improve both completion and route efficiency.
    \item \textbf{Experience Skeleton Memory}, designed from this diagnosis,
    which reduces these errors in simulation and helps a physical robot
    find its way back.
\end{itemize}

\section{Related Work}
\label{sec:related_work}

\paragraph{Environmental Memory for Embodied Navigation.}
Embodied navigation systems use persistent representations to reason beyond the current observation, including visual histories, textual summaries, topological or semantic maps, scene graphs, and learned spatiotemporal memories
\citep{fang2019scene,chaplot2020neural,zhang2024navid,
gu2024conceptgraphs,anwar2025remembr,yang20253d,hu20263dllm}.
Recent work further studies how such memories can be retrieved, compressed, and updated over long-horizon or dynamic interaction
\citep{anwar2025remembr,liu2025dynamem,hu20263dllm}.
SCOPE treats scene memory and episode memory as controlled variables and studies how they affect closed-loop navigation under a fixed navigation system.

\paragraph{From Past Experience to Navigation Action.}
FindingDory separates experience collection from downstream tasks and evaluates whether vision-language models can retrieve task-relevant historical locations from long-horizon embodied experience
\citep{yadav2025findingdory}.
SCOPE extends this question into closed-loop execution: once navigation begins, can a policy continue to relate historical environmental knowledge to its changing current situation?
Mem2Ego instead develops an explicit system for converting persistent global memory into egocentric navigation cues using landmarks, exploration frontiers, visitation history, and camera geometry
\citep{zhang2025mem2ego}.
In the primary SCOPE conditions, the evaluated policy performs this
conversion itself. ESM differs from Mem2Ego in what it records: Mem2Ego
collects descriptions around candidate landmarks, whereas ESM records where
the agent stood when it made each observation and how those positions
connect along its route. We compare the two with the same geometric inputs
in \cref{sec:esm-results}.

\paragraph{Evaluating and Diagnosing Memory Use.}
Recent embodied evaluations increasingly analyze intermediate spatial states and failure sources beyond final task success
\citep{khanna2024goat,majumdar2024openeqa,yang2025thinking,zhang2026theory,liao2026spamem,zhao2026espire}.
Prior work has examined navigation bottlenecks using ground-truth semantic information, compared predicted spatial representations with reference states, studied spatial beliefs during exploration and environmental change, and separated localization from downstream execution.
SCOPE focuses on failures between remembering and acting. By varying memory, substituting ground-truth scene knowledge, intervening at diagnosed decisions with matched controls, and supplying spatial cues at every decision, we distinguish missing knowledge from errors in using it.
\section{SCOPE Benchmark}
\label{sec:benchmark}
\begin{figure*}[t]
    \centering
    \includegraphics[width=\textwidth]{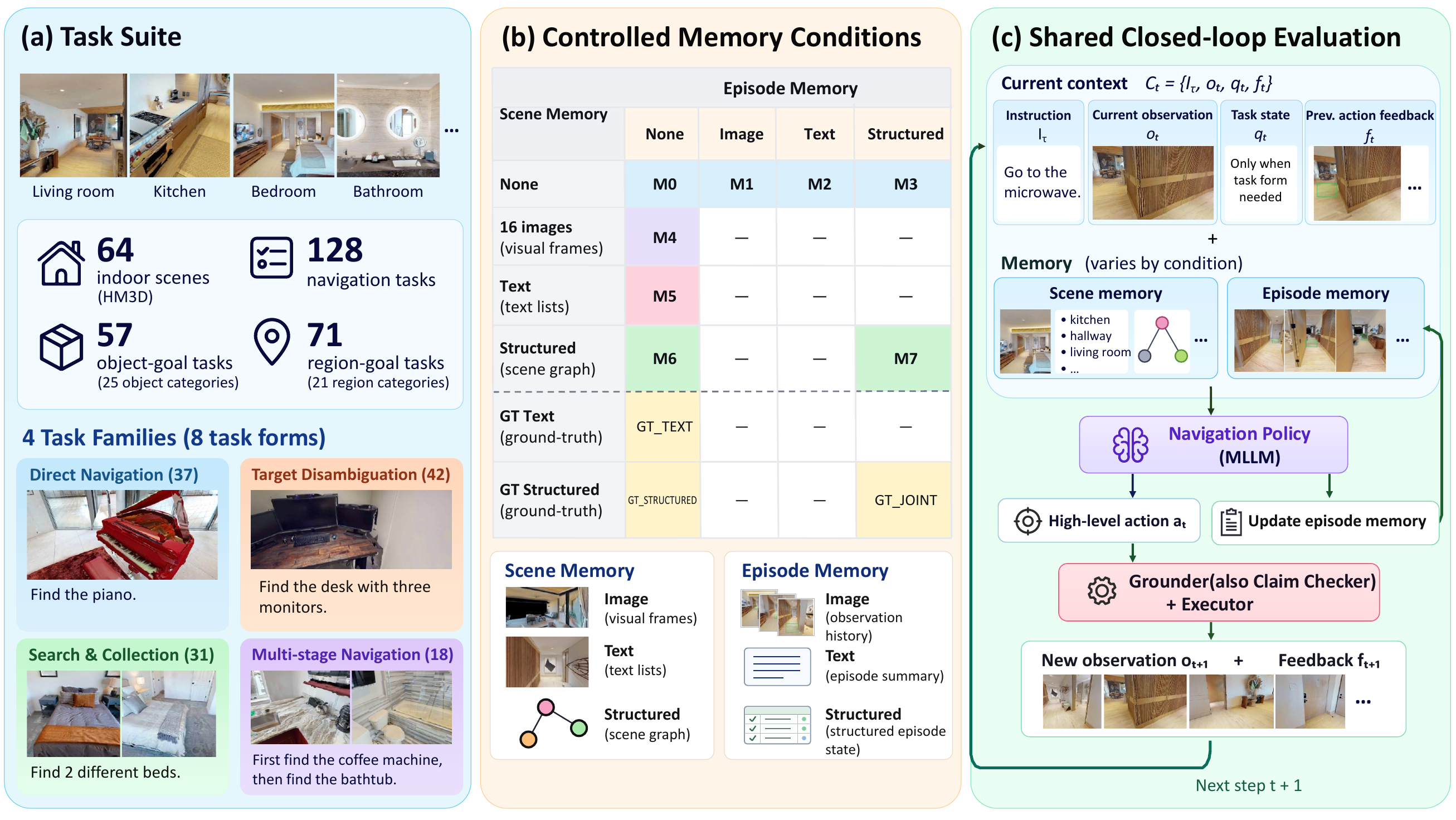}
    \vspace{-3mm}
    \caption{
    \textbf{Overview of the SCOPE benchmark.}
    \textbf{(a)} We construct 128 navigation tasks across 64 HM3D scenes,
    covering four task families and eight task forms.
    \textbf{(b)} We control memory at two timescales: task-independent
    \emph{scene memory} and task-time \emph{episode memory}, and introduce
    GT scene knowledge as a diagnostic intervention.
    \textbf{(c)} In the primary experiments, all conditions share the same
    policy, observation interface, grounding and execution pipeline, and
    evaluation protocol; only the memory available to the policy is varied.
    }
    \label{fig:benchmark-overview}
    \vspace{-2mm}
\end{figure*}

SCOPE defines a controlled closed-loop navigation setting. In the primary
experiments, the task, starting pose, policy, observation interface,
grounding and execution pipeline, evaluation criteria, and high-level
decision budget are held fixed, while the memory available to the policy is
varied. This enables paired comparisons of how different memory conditions
affect behavior on the same navigation problem. A further experiment adds
spatial cues and compares navigation policies (\cref{sec:cue-design}); all
conditions and interventions are introduced in \cref{sec:interventions}.

\subsection{Controlled Memory Evaluation Setting}
\label{sec:task-protocol}

We distinguish two timescales of memory. \emph{Scene memory} contains
task-independent environmental experience acquired before navigation and
remains frozen during execution. \emph{Episode memory} is accumulated from
observations, actions, and interaction history during the current task and may
evolve through closed-loop interaction.

At decision step $t$, the policy receives
\begin{equation}
C_t=\{I_\tau,o_t,q_t,f_t\},
\qquad
a_t\sim\pi_\theta(C_t,M_t),
\label{eq:policy-input}
\end{equation}
where $I_\tau$ is the task instruction, $o_t$ the current egocentric
observation, and $M_t$ the scene and episode memory permitted by the current
condition. The shared task state $q_t$ contains policy-generated bookkeeping
for tasks requiring collection, multiple stages, or return, while $f_t$
provides one-step feedback from the previous decision; neither provides
evaluator-verified location or task progress, nor the correct next action.

\subsection{Task Suite and Diversity}
\label{sec:construction}

We construct 128 navigation tasks across 64 HM3D indoor scenes
~\citep{ramakrishnan2021habitat}, with two different task forms per scene. The suite includes 57 object-goal and 71 region-goal tasks, spanning
25 object categories and 21 region categories. Scenes contain 5--24 annotated
regions, with a median of 13.

We organize the benchmark into four task families:
\emph{Direct Navigation}, \emph{Target Disambiguation},
\emph{Search and Collection}, and \emph{Multi-stage Navigation}.
Together they cover eight concrete forms: object and region navigation,
visual-attribute and spatial-relation disambiguation, candidate-region search,
collection, multi-goal navigation, and return/revisit.
These tasks require more than recognizing a visible target: agents may need
to search among plausible regions, distinguish repeated targets, resolve
ambiguous entrances, traverse cross-region or cross-floor transitions, and
maintain progress across multiple goals. \Cref{app:benchmark-comparison}
compares this coverage with existing benchmarks.

Tasks use difficulty-dependent high-level decision budgets of 30, 45, or 60
steps, held fixed across memory conditions.

\subsection{Shared Closed-loop Agent and Evaluation}
\label{sec:shared-agent}

All native and GT-knowledge conditions use the same closed-loop agent and
execution pipeline. The primary experiments use GPT-5.6 Terra both as the
high-level navigation policy and as the visual grounding module. For cross-policy comparisons, we replace only the high-level
navigation policy with GPT-6 Luna or GPT-6.2 Sol, while retaining the same
GPT-5.6 Terra visual grounder and execution stack.

At each high-level decision, the policy receives four egocentric RGB views
and either selects a visible local target for the next movement or issues a
task-completion claim. A shared visual grounding module maps the
policy-specified target to a local image-space goal from the current
observation, and a fixed local executor carries out the movement using RGB-D
geometry and navmesh-based local planning. Task-level spatial reasoning,
including current localization, memory correspondence, and high-level action
selection, remains with the navigation policy.

For process-level analysis, the closed-loop interface records a structured
decision trace at each step, including the policy's reported current-region
belief, goal belief, selected high-level action and rationale, together with
the grounding result and execution feedback. These logged signals support the
failure analysis in \cref{sec:diagnosis}.

We use strict Success Rate (SR) as the primary metric: a task is counted as
successful only when the policy issues a completion claim satisfying the
target, ordering, and instance constraints. During navigation, Terra checks
whether to accept each claim; the evaluator then scores success against the
ground truth. Following the standard
oracle-success notion in VLN~\citep{anderson2018vision}, we additionally report
Oracle Success Rate (OSR), which records whether the executed trajectory ever
satisfies the task's spatial requirements even if the policy does not issue a
valid completion claim. We also report Success weighted by Path Length (SPL)
for navigation efficiency~\citep{anderson2018evaluation}. All metrics are
averaged over the 128 tasks.
\section{Controlled Memory Conditions and Interventions}
\label{sec:interventions}

SCOPE varies the memory and spatial information available to the
navigation policy while keeping the task, observation interface, grounding
and execution pipeline, and evaluation fixed. We first compare
native scene- and episode-memory conditions, then replace the scene memory
with matched GT variants. We diagnose the remaining failures with
checkpoint interventions, test spatial cues supplied at every decision, and
use these results to design ESM, an episode memory that helps the agent
recognize where it has already been.

\subsection{Native Memory Conditions}
\label{sec:native-memory}

\begin{wraptable}{r}{0.53\columnwidth}
\vspace{-0.8em}
\centering
\small
\setlength{\tabcolsep}{3.5pt}
\begin{tabular}{lll}
\toprule
Condition & Scene Memory & Episode Memory \\
\midrule
M0 & None       & None \\
M1 & None       & Image history \\
M2 & None       & Text events \\
M3 & None       & Structured state \\
M4 & 16 images  & None \\
M5 & Text       & None \\
M6 & Structured & None \\
M7 & Structured & Structured state \\
\bottomrule
\end{tabular}
\vspace{-0.6em}
\end{wraptable}

M0 adds no scene or episode memory to the shared context of
\cref{sec:task-protocol}. M1--M3 preserve task-time experience as a
compact image history, textual events, or a policy-maintained structured state.
M4--M6 are constructed from the same pre-task walkthrough. Images take far
more of the policy's context than text, so M4 retains 16 views sampled
evenly along the walkthrough. M5 condenses up to 160 views into a
task-independent text summary, and M6 reorganizes that summary into places,
objects, and spatial relations. M7 combines the structured scene memory of M6 with a structured
episode state maintained online.

\subsection{GT Scene-Knowledge Intervention}
\label{sec:gt-memory}

Errors in native scene memory make it difficult to distinguish insufficient
environmental knowledge from failures to use available knowledge during
action. The GT variants are built directly from ground-truth scene data.
They provide task-independent knowledge of places, characteristic visual
cues, contained objects, floor assignments, and directly passable
connections.

We expose this knowledge through matched textual and structured interfaces,
yielding
$\mathrm{M5}\!\rightarrow\!\mathrm{GT\_TEXT}$,
$\mathrm{M6}\!\rightarrow\!\mathrm{GT\_STRUCTURED}$, and
$\mathrm{M7}\!\rightarrow\!\mathrm{GT\_JOINT}$.
GT\_JOINT replaces only M7's scene-memory component while retaining the same
policy-maintained structured episode memory. GT knowledge describes rooms
and their connections. Using it means locating oneself, matching these
rooms and connections to the passages in the current view, and selecting
actions. This allows us to ask how much failure can be recovered by
improving scene knowledge, and what failures remain beyond it.

\subsection{Checkpoint-based Failure Diagnosis}
\label{sec:ckp}

For each task that fails under GT\_JOINT, we select a decision checkpoint at which an
observable error can be verified from the trajectory and scene evidence. We
inspect the executed path together with the egocentric observations,
memory, interaction feedback, and policy trace, and use the top-down scene
layout to locate and verify the checkpoint.

From the same checkpoint, we run three matched branches with the same
history and remaining budget: an unmodified continuation (\textbf{B0}), a
\textbf{Targeted} branch, and a \textbf{Sham} branch. Targeted applies one
verified local correction to the identified decision, such as a note that
distinguishes two visible openings. In 30 of the 35 failures the
correction is a note shown before the policy chooses its action; the others
edit the episode memory (4) or the grounding box (1). Sham intervenes at
the same decision through the same channel without the corrective
information. In all three branches, the original
policy controls the rest of the episode, and no further correction is
applied.

\subsection{Spatial Cues at Every Decision}
\label{sec:cue-design}

A checkpoint correction intervenes once in the middle of an episode. To
test whether spatial cues at every decision help, we run a separate experiment in which the agent receives spatial cues
throughout each task. Each condition runs all 128 tasks twice from the
original start pose.

All conditions share the current views, feedback from the preceding
decision, and a fixed textual scene graph: the GT scene knowledge of
\cref{sec:gt-memory} with the position and appearance of each exit
added. The structured episode memory
of GT\_JOINT is not used. We then add cues in the following order, each
computed from ground-truth scene data:
\begin{itemize}
    \item \textbf{Current room.} The name of the room the agent occupies.
    \item \textbf{Exit cues.} The room each exit leads to, marks on exits
    visible in the current views, and approximate directions to exits out
    of view.
    \item \textbf{Full set.} In addition, local path guidance toward
    out-of-view exits, the way the agent entered the current room, and the
    episode's starting point.
\end{itemize}
The scene graph holds view-independent facts. Exit cues add the
view-dependent step of matching visible exits to rooms, which the agent
otherwise performs itself; the policy still decides which room to enter
next and which exit to take. Terra, Luna, and Sol serve as
navigation policies, and Terra performs visual grounding and claim
verification for all three. \Cref{app:cue-details} gives further details.

\subsection{Experience Skeleton Memory}
\label{sec:esm}

Remembering that it came from the bedroom does not tell the agent which
opening leads back there once it has turned around. \textbf{Experience
Skeleton Memory (ESM)} keeps the agent's own route spatially recognizable.
ESM uses the same frozen GT scene knowledge as GT\_JOINT and changes how
the agent records and reuses its own experience during the episode. It has
three parts: the first records the route, the second helps the agent
correct where it believes it has been, and the third helps it match
remembered places to the passages in view
(\cref{fig:app-esm-revision,fig:app-esm-views} show an example).

\textbf{Route skeleton.} The system compresses the executed trajectory into
nodes and edges. Each decision record, containing the observation, the
policy's place judgment and rationale, and the chosen action, is attached
to the node where the agent stood when it made that decision.

\textbf{Revisable place judgments.} When later evidence shows that an
earlier place judgment was wrong, the policy can revise the label of that
decision. The original observation and route are kept. The system groups
connected nodes that share a place label into regions and updates these
regions after each revision.

\textbf{Route in the current view.} Using pose, camera calibration, and
depth, the system projects the traveled skeleton into the current four
views. It marks visited positions, visible route segments, and the points
where the route continues out of sight. The policy sees these marks and the
decision history, not coordinates or camera parameters.

The system maintains the geometry. The policy identifies places, judges
which directions are worth revisiting, and selects the next target, which
the shared Grounder and executor carry out. In simulation, poses come from
the simulator; on the physical robot, from LiDAR odometry, with scene
memory from a pre-task walkthrough.

\section{Experiments and Results}
\label{sec:experiments}

An agent sets out from a bedroom to find a microwave. Its scene memory
places the microwave in the kitchen. The agent steps into the hallway,
then repeatedly returns to the bedroom through the same opening. What
would help it recognize that opening while still in the hallway? We first
vary what the agent can recall about the building and its own journey.
We then return to the moment it chooses which way to go.

\subsection{How much does memory help?}
\label{sec:native-results}

We run GPT-5.6 Terra on 128 tasks in 64 indoor scenes. For each task we
keep the start pose, navigation policy, visual grounding, executor, and
action budgets fixed across the eight memory conditions in
\cref{sec:native-memory}. Scene memory comes from a walkthrough before the
task. Episode memory records what happens along the way. All conditions
include the current views and feedback from the preceding decision.

\begin{table}[htbp]
\centering
\caption{\textbf{Terra on the 128 tasks.} Success rate (SR) requires valid
completion claims. Oracle success rate (OSR) measures how often the
trajectory meets the spatial requirements, even without a valid claim.
Success weighted by path length (SPL) also accounts for distance traveled.
The last column compares M1--M6 with M0 and M7 with M6, in percentage
points (pp). Brackets throughout this section give 95\%
confidence intervals from paired resampling of scenes. Differences are
computed before rounding.}
\label{tab:native-main}
\small
\setlength{\tabcolsep}{3pt}
\begin{tabular*}{\linewidth}{@{\extracolsep{\fill}}llllrrrl@{}}
\toprule
ID & Scene & Episode & Successes & SR (\%) & OSR (\%) & SPL & $\Delta$SR (pp) [95\% CI] \\
\midrule
M0 & None & None & 54/128 & 42.19 & 46.88 & 0.2640 & -- \\
M1 & None & Images & 65/128 & 50.78 & 53.91 & 0.3231 & $+8.59~[+0.78,+16.41]$ \\
M2 & None & Text & 55/128 & 42.97 & 47.66 & 0.2943 & $+0.78~[-7.81,+9.38]$ \\
M3 & None & Structured & 63/128 & 49.22 & 53.13 & 0.3260 & $+7.03~[-0.78,+14.84]$ \\
\midrule
M4 & 16 images & None & 66/128 & 51.56 & 57.03 & 0.4040 & $+9.38~[-0.78,+19.53]$ \\
M5 & Text & None & 84/128 & \textbf{65.63} & \textbf{69.53} & \textbf{0.5181} & $+23.44~[+13.28,+33.59]$ \\
M6 & Structured & None & 80/128 & 62.50 & 63.28 & 0.4514 & $+20.31~[+9.38,+31.25]$ \\
M7 & Structured & Structured & 81/128 & 63.28 & 65.63 & 0.4633 & $+0.78~[-6.25,+8.59]$ \\
\bottomrule
\end{tabular*}
\end{table}

\textbf{A text summary of the building yields the largest gain.}
Terra completes 54 tasks without persistent memory (M0), 66 with 16
sampled walkthrough views (M4), 84 with a text summary of up to 160 views
(M5), and 80 with that summary organized by place, object, and connection
(M6) (\cref{tab:native-main}).

We also evaluate M0 and M7 with GPT-6 Luna. Combining structured scene
and episode memory (M7) raises success by more than 20 pp over M0 for both
policies (\cref{tab:policy2}).

\begin{table}[htbp]
\centering
\caption{\textbf{Joint memory across two policies.} We change the
high-level policy and keep visual grounding and execution fixed. M0 and M7
report SR (\%) on the same 128 tasks. The last column gives the paired
change in pp.}
\label{tab:policy2}
\small
\setlength{\tabcolsep}{4pt}
\begin{tabular*}{\linewidth}{@{\extracolsep{\fill}}lrrl@{}}
\toprule
Policy & M0 & M7 & M7 $-$ M0 \\
\midrule
Terra & 42.19 & 63.28 & $+21.09~[+11.72,+31.25]$ \\
Luna & 25.00 & 47.66 & $+22.66~[+14.06,+31.25]$ \\
\bottomrule
\end{tabular*}
\end{table}

\Needspace{4\baselineskip}
\textbf{Adding episode memory to scene memory changes little.}
Terra completes 80 tasks with structured scene memory alone (M6) and 81
when it also keeps structured episode memory (M7)
(\cref{app:paired-effects}). Aggregate success alone cannot show how the
agent uses its memory.

\subsection{Does better scene knowledge resolve the failures?}
\label{sec:gt-results}

A walkthrough may miss a room or leave its connections ambiguous. We
replace the information derived from the walkthrough with ground-truth (GT)
scene knowledge while keeping each episode-memory interface fixed
(\cref{sec:gt-memory}). GT scene knowledge tells the agent which rooms
connect and what they contain. The agent still has to locate itself and identify the
corresponding passages in its current view.

\begin{figure}[htbp]
\centering
\includegraphics[width=\linewidth]{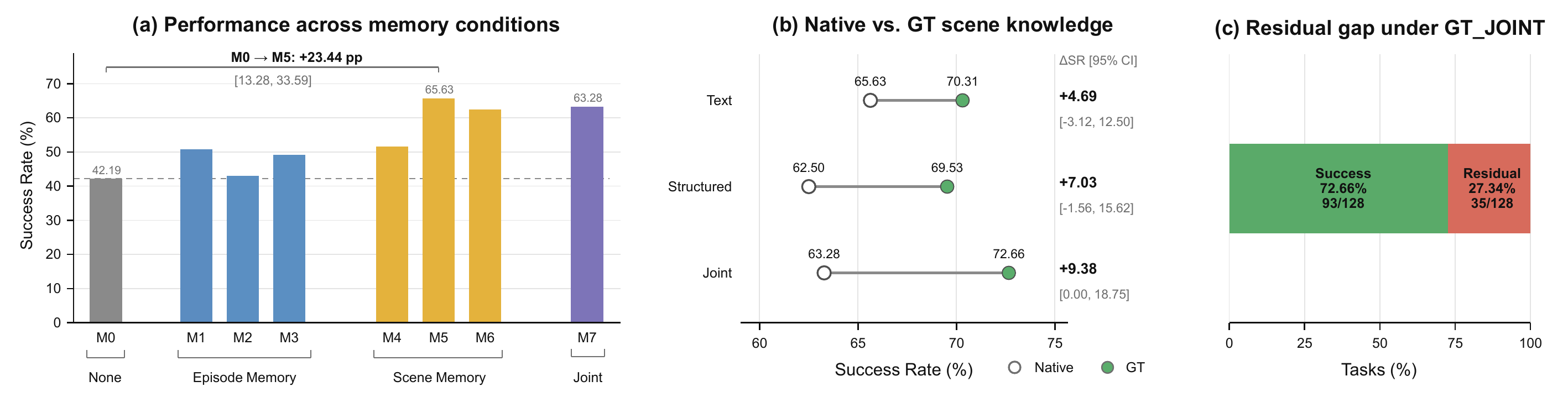}
\caption{\textbf{What changes when scene memory improves?} (a) Success
rates for the eight memory conditions. (b) Replacing scene memory with
GT scene knowledge raises success by 4.69, 7.03, and 9.38 pp for text,
structured, and joint memory, respectively. (c) With GT scene knowledge and
structured episode memory (GT\_JOINT), Terra completes 93 tasks and fails
on 35.}
\label{fig:main-results}
\end{figure}

\textbf{Terra completes more tasks with GT scene knowledge in all three comparisons.}
Successes rise from 84 to 90 for text (M5), from 80 to 89 for structured
scene memory (M6), and from 81 to 93 when Terra also keeps structured
episode memory (M7) (\cref{fig:main-results}).

Better scene knowledge helps, but Terra still fails on 35 tasks under
GT\_JOINT, spanning all four task families.
We return to these episodes to ask what information the agent had when it
went wrong.

\subsection{Where does the agent lose its way?}
\label{sec:diagnosis}

\textbf{The agent can name the right room and still choose the wrong passage.}
At decision 20 in the microwave search, the agent correctly places itself
in the hallway and the microwave in the adjoining open-plan kitchen and
living area. It intends to enter that room next. It selects the wide
opening behind it, reporting that it leads to the dining area of that room. Walking
through that opening takes it back into the bedroom. The error lies in
matching the intended room to a passage in view.

We examine six stages of navigation. \emph{Current localization}
determines where the agent is, and \emph{goal localization} where it needs
to go. \emph{Egocentric correspondence} links a remembered place or
connection to an entrance, direction, or region in the current view, as in
the microwave example. \emph{Visual grounding} locates the selected target
in the image. \emph{Execution} translates that selection into movement.
\emph{Claim} covers whether the agent correctly reports reaching a target
or completing the task. We record a persistent
episode-memory error separately when an incorrect entry affects a later
decision (\cref{app:diagnosis-taxonomy}).

For each of the 35 failures, we compare the agent's stated location, goal,
rationale, and chosen action
with the available memory, current views, visual grounding result, and
actual movement.
A trajectory can contain several errors. We use independent scene and
trajectory evidence to assign one primary error per episode.
Two additional annotators, without seeing the primary attribution,
independently label all 35 cases. Each agrees with it in 34 cases (Cohen's
$\kappa=0.962$ for each comparison, \cref{app:diagnosis-annotation}).

\textbf{Localization and correspondence account for 24 of 35 failures.}
The agent misidentifies its current location in 9 cases and the goal
location in 3. Egocentric correspondence is the largest single category,
with 12 cases (\cref{fig:diagnosis-results}a). The remaining 11 involve
visual grounding (7), execution (1), a completion claim (2), or a persistent
error in episode memory (1).

\subsection{Can one correction change the outcome?}
\label{sec:checkpoint-intervention}

For each of the 35 failed GT\_JOINT episodes, we select a checkpoint
where the evidence supports a specific correction to the diagnosed error.
We run three continuations from that checkpoint, each with the same
history and remaining budget.

In B0, the agent tries again unaided. In Targeted, we provide a single
local correction. In Sham, we intervene at the same time and through the
same channel as in Targeted but withhold the corrective information.
For an error like the one at decision 20, the targeted note states a
verified fact that distinguishes the visible openings. The Sham note
describes the same view without that fact. The original policy controls
the rest of each run. We score each run on whether the agent completes
the full task (\cref{app:ckp-protocol}).

\begin{figure}[!ht]
\centering
\includegraphics[width=\linewidth]{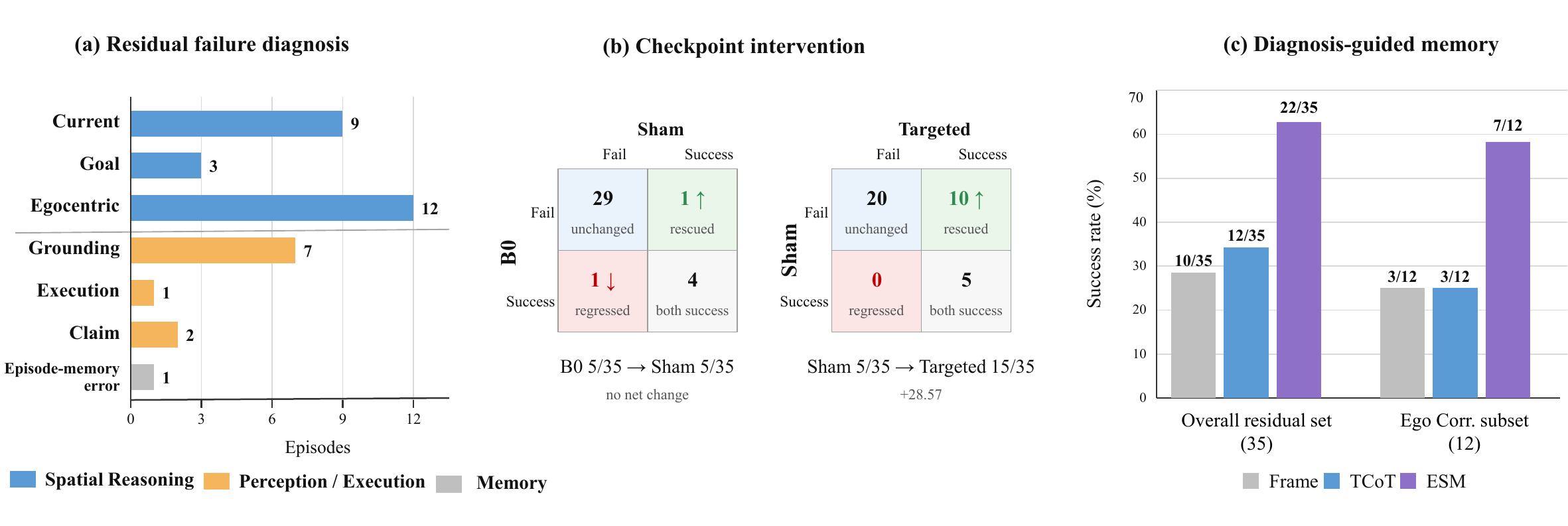}
\caption{\textbf{Failure diagnosis and two tests on the same 35 tasks.}
(a) Primary errors in the original GT\_JOINT failures. (b) From matched
checkpoints, Targeted gains ten successes over Sham and loses none.
(c) In runs from the original start pose (\cref{sec:esm-results}),
Experience Skeleton Memory (ESM) raises success by 34.29 pp
$[+14.71,+54.84]$ over a sampled visual history (Frame) and 28.57 pp
$[+7.69,+51.35]$ over a text event log (TCoT).}
\label{fig:diagnosis-results}
\end{figure}

\textbf{Targeted correction yields 10 additional completions.}
B0 and Sham each complete 5 of 35 tasks. Targeted completes 15
(\cref{fig:diagnosis-results}b), including all five that succeed under
Sham. The paired gain over Sham is $+28.57$ pp $[+13.89,+45.45]$. In
the 24 cases involving current localization, goal localization, or
egocentric correspondence, Targeted completes 9 tasks and Sham completes 2
(\cref{app:ckp-by-category}).

Twenty tasks still end in failure after a targeted correction.
Of the 12 correspondence cases, Targeted completes 3 and Sham completes 1. The correction is applied once, and in most of the
other nine the agent again matches a remembered place to the wrong passage at
a later junction. Would the agent benefit from spatial cues at every
decision?

\subsection{Is knowing the current room enough?}
\label{sec:exit-cues}

In \cref{sec:diagnosis}, the agent identified the hallway correctly and
still missed the entrance to the kitchen. What do exit cues add when the
agent already receives its current room label?

In the cue experiment (\cref{sec:cue-design}), Terra first receives the
current room label, which still leaves it to choose the next room and find
its entrance. We then add exit cues.

\textbf{Terra completes 19 more episodes with exit cues.}
With the scene graph alone, Terra completes 199 of 256 episodes. Adding
the current room label leaves the total unchanged as gains on some tasks
offset losses on others. Exit cues raise the count to \textbf{218 of 256}
(\cref{tab:exit-cues}), a paired gain of $+7.42$ pp $[+1.56,+12.89]$.

\begin{table}[htbp]
\centering
\caption{\textbf{How do exit cues affect navigation?} Both conditions
include the scene graph and the current room. We measure completion over
all episodes and route efficiency over tasks completed in all four runs.
The first difference is in pp and the second is in SPL units.}
\label{tab:exit-cues}
\small
\setlength{\tabcolsep}{3pt}
\begin{tabular*}{\linewidth}{@{\extracolsep{\fill}}lrrl@{}}
\toprule
Outcome & Room & Room + exits & Change [95\% CI] \\
\midrule
Completed & 199/256 (77.73\%) & 218/256 (85.16\%) & $+7.42~[+1.56,+12.89]$ \\
Mean SPL on 82 tasks & 0.801 & 0.871 & $+0.070~[+0.034,+0.108]$ \\
\bottomrule
\end{tabular*}
\end{table}

\textbf{Exit cues improve route efficiency on tasks Terra completes in all four runs.}
Suppose the agent eventually finds the microwave. The trips back to the
bedroom remain part of its route, but the episode no longer appears among
the failures. SPL is zero for a failed episode, so across all tasks a
higher SPL can reflect either more completions or shorter routes. To
isolate route efficiency, we compare the 82 tasks in 55 scenes that Terra
completes in all four runs. With success at 100\% under both conditions,
mean SPL rises from 0.801 to 0.871. Comparing the two-run means
for each task, 53 improve, 22 decline, and 7 are unchanged.

\subsection{How do the gains vary across navigation policies?}
\label{sec:cue-policies}

An agent that already succeeds on most tasks has little room to improve its
success rate. Can spatial cues still shorten its routes? We compare Luna,
Terra, and Sol with the scene graph alone and with the full set of cues
(\cref{sec:cue-design}).

\begin{table}[htbp]
\centering
\caption{\textbf{Adding the full set of spatial cues.} For each condition
we report completed episodes and SR over two runs of the same 128 tasks.
Each gain compares the two conditions within one policy.}
\label{tab:cue-policies}
\small
\setlength{\tabcolsep}{4pt}
\begin{tabular*}{\linewidth}{@{\extracolsep{\fill}}lrrl@{}}
\toprule
Policy & Scene graph & Graph + full cues & $\Delta$SR (pp) [95\% CI] \\
\midrule
Luna & 151/256 (58.98\%) & 199/256 (77.73\%) & $+18.75~[+11.33,+25.79]$ \\
Terra & 199/256 (77.73\%) & 234/256 (91.41\%) & $+13.67~[+8.20,+19.53]$ \\
Sol & 233/256 (91.02\%) & 242/256 (94.53\%) & $+3.52~[0.00,+7.42]$ \\
\bottomrule
\end{tabular*}
\end{table}

\textbf{Sol gains little in success rate but takes shorter routes.}
Sol completes 233 episodes with the graph alone and 242 with the full cues
(\cref{tab:cue-policies}), a gain 10.16 pp smaller than Terra's
$[+4.69,+16.02]$. On the 110 tasks that Sol completes in all four runs, mean SPL rises from
0.916 to 0.948 with the full cues ($+0.031$ $[+0.013,+0.054]$). The largest
SPL gain occurs on one of the microwave searches in this experiment. With the scene graph alone, Luna
and Terra each fail both times; with the full cues, each succeeds twice.
Sol finds the microwave in all four runs but travels 29.6 and 38.3\,m with
the graph alone, and 17.1 and 17.2\,m with the full cues.

In the cue experiments, the system tells the agent which exits lead where
and, in the full set, even how it entered the current room. In the hallway
outside the bedroom, the agent had this evidence of its own: it had just
walked out of that room.

\subsection{Can an agent recognize the way it came?}
\label{sec:esm-results}

The structured episode memory in GT\_JOINT can record that the agent
walked from the bedroom into the hallway. After a turn, the agent must still recognize the opening it came
through. Experience Skeleton Memory (ESM, \cref{sec:esm}) links each
observation to the agent's position and the agent's belief about which
place it occupied. The agent can revise that belief while preserving the original
observation and route. ESM uses pose, depth, and camera calibration to
project the traveled route into the current views, letting the policy
compare the openings it sees with the path it took.

\Needspace{5\baselineskip}
\textbf{With ESM, Terra completes 22 of the 35 previously failed tasks.}
In simulation, we keep the same frozen GT scene knowledge and change how
the agent records its experience. We restart each task at its original
pose and provide no checkpoint corrections. Terra completes 10 tasks with
the image history of M1 (Frame), 12 with the text event log of M2 (TCoT), and 22
with ESM.
On the 12 tasks diagnosed with egocentric correspondence errors, Terra
completes 3 with Frame, 3 with TCoT, and 7 with ESM
(\cref{fig:diagnosis-results}c).

Across all 128 tasks, ESM succeeds on 88 of the 93 tasks GT\_JOINT
completed. The 22 gains and 5 losses yield a net increase of 17 successes.
A second run of all 128 tasks with the design frozen (the repeat
evaluation) also favors ESM (\cref{tab:esm-fullset}).

\begin{table}[!ht]
\centering
\caption{\textbf{ESM and its baselines.} Each row compares successes and SR
(\%) on the same tasks within one evaluation. Both repeat comparisons use
the same 105 ESM successes. The new-scene test comprises 64 tasks in 32
held-out scenes. GOAT-Bench counts subtasks.}
\label{tab:esm-fullset}
\label{tab:esm-validation}
\small
\setlength{\tabcolsep}{3pt}
\begin{tabular*}{\linewidth}{@{\extracolsep{\fill}}llrrl@{}}
\toprule
Setting & Baseline & Baseline results & ESM results & $\Delta$SR (pp) [95\% CI] \\
\midrule
Original, Terra & GT\_JOINT & 93/128 (72.66) & 110/128 (85.94) & $+13.28~[+6.25,+21.09]$ \\
Repeat, Terra & GT\_JOINT & 90/128 (70.31) & 105/128 (82.03) & $+11.72~[+3.91,+20.31]$ \\
Repeat, Terra & Mem2Ego & 90/128 (70.31) & 105/128 (82.03) & $+11.72~[+3.12,+20.31]$ \\
\midrule
New scenes, Terra & GT\_JOINT & 40/64 (62.50) & 48/64 (75.00) & $+12.50~[+1.56,+23.44]$ \\
New scenes, Luna & GT\_JOINT & 32/64 (50.00) & 39/64 (60.94) & $+10.94~[+3.12,+18.75]$ \\
GOAT-Bench, Terra & GT\_JOINT & 80/119 (67.23) & 90/119 (75.63) & $+8.40~[+1.56,+17.39]$ \\
\bottomrule
\end{tabular*}
\end{table}

\textbf{ESM has fewer current-localization and correspondence errors than Mem2Ego.}
We compare ESM with our implementation of Mem2Ego \citep{zhang2025mem2ego}
in the repeat evaluation. Both systems receive the same types of geometric
input from the simulator, including pose, depth, and camera calibration;
\cref{sec:related_work} describes how their memories differ. We apply the categories from \cref{sec:diagnosis}
to each system's failures, with annotators blind to the method.

\begin{table}[!ht]
\centering
\caption{\textbf{Primary errors in the repeat evaluation.} Each column
counts the failures of one system on the same 128 tasks.}
\label{tab:memory-failures}
\small
\begin{tabular*}{0.84\linewidth}{@{\extracolsep{\fill}}lrr@{}}
\toprule
Primary error & Mem2Ego & ESM \\
\midrule
Current localization & 11 & 4 \\
Goal localization & 2 & 2 \\
Egocentric correspondence & 16 & 7 \\
\textbf{First three combined} & \textbf{29} & \textbf{13} \\
All other errors & 9 & 10 \\
\midrule
All failures & 38 & 23 \\
\bottomrule
\end{tabular*}
\end{table}

\Needspace{4\baselineskip}
The three categories that accounted for 24 of the original 35 failures
occur 29 times with Mem2Ego and 13 with ESM (\cref{tab:memory-failures}).
The difference lies in matching memory to the view (16 versus 7) and
locating the agent (11 versus 4); other errors are similar (9 versus 10).
Further ablations of ESM components are reported in
\cref{app:matched-input}.

\textbf{ESM also improves success in new scenes and on GOAT-Bench.}
With the design frozen, we compare ESM with GT\_JOINT on 64 tasks in new
scenes using Terra and Luna, and on 119 subtasks from GOAT-Bench
\citep{khanna2024goat} using Terra. ESM raises success by 12.50 pp with
Terra and 10.94 pp with Luna in new scenes, and by 8.40 pp on GOAT-Bench
(\cref{tab:esm-fullset}).

\Needspace{5\baselineskip}
\textbf{The physical robot completes four more tasks with ESM.}
We run 20 tasks in two indoor environments on a DEEP Robotics Lynx M20.
Both systems use the same walkthrough memory, starting poses, and executor.
The robot estimates its motion with LiDAR odometry, and a human checks each
claimed outcome. The structured episode-memory baseline completes 8 tasks
and ESM completes 12. Seven tasks succeed with both systems, five only with
ESM, and one only with the baseline (\cref{app:robot}).

In one task, the robot must leave office 4, visit the pantry, and return to
office 4. Both runs reach the pantry. On the way back, several office doors
look alike from the hallway. The baseline enters office 3. With ESM, the
robot returns to office 4 (\cref{fig:robot-roundtrip}).

\Needspace{13\baselineskip}
\section{Conclusion}
\label{sec:conclusion}

We introduced \textbf{SCOPE} to tell whether a memory-equipped agent fails
because it lacks knowledge or because it fails to use it. With ground-truth
scene knowledge, the agent still fails mainly in locating itself and in
matching remembered places to its current view. A single targeted
correction changes the outcome of some of these tasks, but matching errors
recur at later junctions. Spatial cues at every decision raise completion
and make routes more direct, a difference that success rates alone do not
reveal. Experience Skeleton Memory, designed from this diagnosis, makes
both kinds of error less frequent than Mem2Ego does with the same inputs, and helps a physical robot find its way back.

In the microwave search, the agent needed to recognize the opening back to
the bedroom so it could pass it by. On the way back from the pantry, the
robot needed to recognize the office entrance so it could go back in. In
both hallways, memory has to guide the choice while the agent is still
outside. Recognizing the room from the inside is \emph{one decision too late}.

\section*{AI Use Statement}

Generative AI tools assisted with drafting, language editing, figure
preparation, and software implementation. The authors reviewed all
AI-assisted content, verified the results, claims, and citations, and take
full responsibility for the paper.

\bibliographystyle{unsrtnat}
\bibliography{main}

\clearpage
\appendix
\section{Task Suite}
\label{app:benchmark-details}

The benchmark contains 128 navigation tasks in 64 HM3D scenes, two per
scene: 57 object-goal and 71 region-goal tasks covering 25 object and 21
region categories. Scenes contain 5--24 annotated regions (median 13).
\Cref{tab:app-task-taxonomy} lists the four task families and eight task
forms, and \cref{tab:app-task-examples} gives one instruction per form.

\begin{table*}[ht]
\centering
\caption{Task families and forms. The number of tasks of each form is given in the
third column.}
\label{tab:app-task-taxonomy}

\vspace{1mm}
\footnotesize
\setlength{\tabcolsep}{4pt}
\renewcommand{\arraystretch}{1.08}

\begin{tabularx}{\textwidth}{@{}p{0.17\textwidth} p{0.20\textwidth} c >{\raggedright\arraybackslash}X@{}}
\toprule
\textbf{Family} & \textbf{Task form} & \textbf{\#} & \textbf{Completion structure} \\
\midrule

\multirow{2}{*}{\makecell[l]{Direct\\Navigation}}
& Object navigation
& 23
& Reach and complete a single specified object target. \\

& Region navigation
& 14
& Reach and complete a single specified region target. \\

\midrule

\multirow{2}{*}{\makecell[l]{Target\\Disambiguation}}
& \makecell[l]{Visual-attribute\\disambiguation}
& 24
& Select the intended target using distinguishing visual or content attributes. \\

& \makecell[l]{Spatial-relation\\disambiguation}
& 18
& Select the intended target using a specified relation to an anchor object or region. \\

\midrule

\multirow{2}{*}{\makecell[l]{Search \&\\Collection}}
& \makecell[l]{Candidate-region\\search}
& 10
& Find a fixed object target given one or more candidate semantic region types in which it may occur. \\

& Collection
& 21
& Complete a set of distinct valid instances, either up to a required quota or over the complete target set. \\

\midrule

\multirow{2}{*}{\makecell[l]{Multi-stage\\Navigation}}
& Multi-goal
& 10
& Complete multiple targets in the specified order. \\

& Return / revisit
& 8
& Complete an outbound target and then revisit a designated earlier location or starting region. \\

\bottomrule
\end{tabularx}
\vspace{-1mm}
\end{table*}

Collection tasks use one of two completion modes. Six \emph{quota} tasks
require any two distinct valid instances; the other 15 are
\emph{exhaustive} and require every valid instance, with the set size stated
in 12 of their instructions. Completing the same physical instance twice
earns no additional credit.

Each instruction refers to observable attributes, region types, or spatial
relations, while the evaluator binds the task to fixed physical targets.
Every task is verified to be completable in Habitat-Sim before evaluation.
The suite contains 13 easy, 51 medium, and 64 hard tasks, with high-level
decision budgets of 30, 45, and 60 steps, respectively, and a cap of 900
low-level actions.

\begin{table*}[t]
\centering
\caption{Representative instructions, one per task form.}
\label{tab:app-task-examples}

\vspace{1mm}
\footnotesize
\setlength{\tabcolsep}{5pt}
\renewcommand{\arraystretch}{1.05}

\begin{tabularx}{\textwidth}{@{}p{0.20\textwidth} >{\raggedright\arraybackslash}X p{0.10\textwidth}@{}}
\toprule
\textbf{Task form} & \textbf{Instruction} & \textbf{Difficulty} \\
\midrule

Object navigation
& ``Go to the stove''
& Easy \\

Region navigation
& ``Go to the laundry room.''
& Medium \\

\makecell[l]{Visual-attribute\\disambiguation}
& ``Go to the long, multi-seat sofa in the corridor.''
& Medium \\

\makecell[l]{Spatial-relation\\disambiguation}
& ``Go to the bedroom with an en-suite bathroom.''
& Medium \\

\makecell[l]{Candidate-region\\search}
& ``Find the computer monitor. It may be in a study or bedroom.''
& Hard \\

Collection
& ``Find all 2 bedrooms''
& Medium \\

Multi-goal
& ``Go to the bathroom on the half-level immediately below the kitchen level, then the bathroom on the half-level immediately above the kitchen level, then the kitchen.''
& Hard \\

Return / revisit
& ``Go to the dining area, then return to the study with glass double doors.''
& Medium \\

\bottomrule
\end{tabularx}
\vspace{-1mm}
\end{table*}

\subsection{Comparison with Existing Benchmarks}
\label{app:benchmark-comparison}

\Cref{tab:app-coverage} lists what memory helps track in each SCOPE task
form; ObjectNav, MultiON, and GOAT together cover three of these forms.
With the same memory conditions on
GOAT-Bench~\citep{khanna2024goat}, GT\_JOINT improves on M0 by 9.24 pp,
compared with 30.47 pp on SCOPE (\cref{tab:app-goat}).

\begin{table}[ht]
\centering
\caption{What each task type requires remembering within the step budget, and
coverage by existing benchmarks.}
\label{tab:app-coverage}
\small
\begin{tabularx}{\linewidth}{>{\raggedright\arraybackslash}X >{\raggedright\arraybackslash}X cccc}
\toprule
Task and example & What memory helps track & ObjectNav & MultiON & GOAT & SCOPE \\
\midrule
Collection: ``Find all bedrooms.'' & how many bedrooms there are, which were already found & & & & \checkmark \\
Return: ``the dining area, then return to the study'' & where the agent came from, how to go back & & & & \checkmark \\
Candidate search: ``the monitor \ldots may be in a study or bedroom'' & which studies and bedrooms were already searched & & & & \checkmark \\
Relation: ``the bedroom connected to the storage room'' & where the storage room is, which bedroom connects to it & & & & \checkmark \\
Region: ``Go to the laundry room.'' & which room is the laundry room & & & & \checkmark \\
Multi-goal: ``the bathroom on the half-level below the kitchen, then \ldots'' & floor structure and progress so far & & \checkmark & \checkmark & \checkmark \\
Attribute: ``the long, multi-seat sofa in the corridor'' & which of several sofas matches & & & \checkmark & \checkmark \\
Object: ``Go to the stove.'' & where the stove was seen, how to get there & \checkmark & \checkmark & \checkmark & \checkmark \\
\bottomrule
\end{tabularx}
\end{table}

\section{Memory Conditions}
\label{app:native-memory}

\Cref{tab:app-native-memory} summarizes the native conditions. Scene memory
is frozen before the task; episode memory is reset for each task and
updated online.

\paragraph{Scene memory.} Each scene has one walkthrough recorded before the
tasks were defined: 59 scenes use coverage-driven automatic acquisition and
five use human demonstrations. The recordings contain 79--809 RGB frames.
M4 keeps 16 frames sampled evenly along the traveled path. M5 describes up
to 160 frames in overlapping chunks of eight and merges the descriptions
into a scene-level text summary, without access to any task. M6 organizes
the M5 text into places, objects, connections, relative floors, and
uncertainties.

\paragraph{Episode memory.} M1 shows up to 16 earlier decision images with
their grounding boxes (the six most recent and up to ten sampled earlier
ones). In M2, the policy writes a short event summary after each decision;
up to 64 events are kept. In M3, the policy maintains a structured state with
its current-place belief, remembered places, connections, and exploration
status (up to 64 places and 128 connections), updated through explicit
additions and edits. All episode memories are written by the policy itself.
M7 combines the scene memory of M6 with the episode memory of M3.

\begin{table*}[t]
\centering
\caption{Native memory conditions.}
\label{tab:app-native-memory}
\vspace{1mm}
\footnotesize
\setlength{\tabcolsep}{5pt}
\renewcommand{\arraystretch}{1.08}
\begin{tabularx}{\textwidth}{
@{}c
p{0.20\textwidth}
p{0.22\textwidth}
>{\raggedright\arraybackslash}X@{}
}
\toprule
\textbf{Cond.} & \textbf{Scene memory} & \textbf{Episode memory}
& \textbf{Construction / update} \\
\midrule

M0 & None & None
& Shared current context only; no additional persistent memory. \\

M1 & None & Image history
& Up to 16 sampled decision images with their executed grounding boxes. \\

M2 & None & Text events
& Policy-generated event summaries retained chronologically, up to 64 events. \\

M3 & None & Structured state
& Policy-maintained place, connection, exploration, and task state. \\

\midrule

M4 & 16 images & None
& Sixteen walkthrough frames sampled evenly along the traveled path. \\

M5 & Text & None
& Task-independent text summary of up to 160 walkthrough frames. \\

M6 & Structured & None
& Places, objects, and connections extracted from the M5 summary. \\

M7 & Structured & Structured state
& The same frozen scene memory as M6 together with the same online structured
episode-state interface as M3. \\

\bottomrule
\end{tabularx}
\end{table*}

\paragraph{GT scene knowledge.}
\label{app:gt-memory}
The GT variants are compiled from scene annotations: places and their visual
cues, contained objects and their appearance, floor assignments, and directly
passable connections. The same fact set is rendered as text for GT\_TEXT and
as structured entries for GT\_STRUCTURED and GT\_JOINT
(\cref{tab:app-gt-renderings}). Place and object identifiers are opaque, and
no metric coordinates are included.

\begin{table*}[t]
\centering
\caption{Both GT interfaces render the same scene facts.}
\label{tab:app-gt-renderings}
\vspace{1mm}
\footnotesize
\setlength{\tabcolsep}{5pt}
\renewcommand{\arraystretch}{1.08}
\begin{tabularx}{\textwidth}{
@{}p{0.20\textwidth}
>{\raggedright\arraybackslash}X
>{\raggedright\arraybackslash}X@{}
}
\toprule
\textbf{Canonical fact}
& \textbf{GT\_TEXT}
& \textbf{GT\_STRUCTURED} \\
\midrule

Place identity / type
& Natural-language place description
& Explicit place entry with an opaque scene-local ID \\

Visual cues
& Appearance cues described in text
& \texttt{visual\_cues} associated with the place \\

Contained objects
& Object categories and appearance described within the place
& Explicit object entries attached to the place \\

Floor assignment
& Floor or relative-level information expressed in text
& Explicit floor assignment for each place \\

Connectivity
& Directly passable neighboring places described in text
& Explicit bidirectional passable connections \\

\bottomrule
\end{tabularx}
\end{table*}

\section{Agent and Metrics}
\label{app:agent-evaluation}

\paragraph{Policies.} GPT-5.6 Terra is the primary navigation policy. GPT-6
Luna and GPT-6.2 Sol replace only the navigation policy. In all
experiments, Terra performs visual grounding and claim verification
(\cref{tab:app-model-config}).

\begin{table*}[t]
\centering
\caption{Inference configurations.}
\label{tab:app-model-config}
\vspace{1mm}
\footnotesize
\setlength{\tabcolsep}{6pt}
\renewcommand{\arraystretch}{1.08}
\begin{tabularx}{\textwidth}{
@{}>{\raggedright\arraybackslash}X
p{0.25\textwidth}
c
c
c@{}
}
\toprule
\textbf{Component}
& \textbf{Model}
& \textbf{Temp.}
& \textbf{Reasoning}
& \textbf{Max tokens} \\
\midrule

Primary navigation / Frame / TCoT / ESM
& GPT-5.6 Terra
& 0
& medium
& 8192 \\

Navigation / claim Grounder
& GPT-5.6 Terra
& 0
& medium
& 4096 \\

Native Text builder
& GPT-5.6 Terra
& 0
& disabled
& 4096 per chunk \\

Native Structured builder
& GPT-5.6 Terra
& 0
& low
& 8192 \\

Luna navigation
& GPT-6 Luna
& 0
& medium
& 8192 \\

Sol navigation
& GPT-6.2 Sol
& 0
& medium
& 8192 \\

\bottomrule
\end{tabularx}
\end{table*}

\paragraph{Input.} At each decision, the policy receives the instruction, four
$480\times480$ egocentric RGB views with about $90^\circ$ field of view
(forward, left, behind, right), the decision index, the memory allowed by the
condition, and feedback on the previous decision: its action, the selected
view with the grounding box, and up to two intermediate frames. The policy
writes a review of whether the previous step succeeded. For the 21
collection, 10 multi-goal, and 8 return tasks, a shared task state lists the
claims the policy has made.

\paragraph{Actions.} A \texttt{goto} action selects one of the four views, a
description of a visible local target, a coarse position hint, a distance bin
(short, medium, or far), and optionally stair traversal. A \texttt{claim}
action declares that a task milestone has been reached and whether it is the
final one.

\paragraph{Grounding and execution.} The Grounder predicts a bounding box for
the described target in the selected view. Object claims are verified on the
selected view and region claims on all four views; a claim may be converted
into a short approach instead. The executor back-projects the box with RGB-D
geometry and uses simulator pose and the navmesh to move to the selected
target, with 0.25\,m steps, $30^\circ$ turns, at most 15 planner steps per
segment, and a 0.75\,m reach radius. The policy decides where to go; the
executor carries out the local movement.

\paragraph{Decision trace.} Each step records the policy's current-location
belief, goal belief, review of the previous step, rationale, and action,
together with the grounding result, claim outcome, execution outcome, and
images. \Cref{app:diagnosis} uses these records.

\paragraph{Metrics.} A task succeeds (SR) only when the policy's claims
satisfy its target, order, count, and instance constraints. OSR asks whether
the executed trajectory ever satisfies the spatial requirements, even without
a valid claim. SPL is
\begin{equation}
\mathrm{SPL}_i=\mathrm{SR}_i\,
\frac{L_i^{\mathrm{ref}}}{\max(L_i^{\mathrm{agent}},L_i^{\mathrm{ref}})},
\end{equation}
where $L_i^{\mathrm{agent}}$ is the executed path length and
$L_i^{\mathrm{ref}}$ is the geodesic length of the required route: to the
target, through the ordered legs, or over the required collection targets.
An episode ends when the policy makes a final accepted claim or exhausts its
budget.

\section{Statistics and Complete Results}
\label{app:statistics}

\subsection{Confidence Intervals}
\label{app:bootstrap}

For a paired comparison between two conditions, we report the difference in
SR and a 95\% confidence interval from a scene-clustered paired bootstrap.
Each replicate samples the 64 scenes with replacement, keeps both tasks of
each sampled scene with their outcomes under all compared conditions, and
recomputes the difference. We use 100,000 replicates and report the 2.5th and
97.5th percentiles. Analyses of the 35 GT\_JOINT failures resample their 28
scenes in the same way.

\subsection{Complete Results}
\label{app:complete-main-results}

\Cref{tab:app-all-results} lists all native and GT conditions.

\begin{table*}[t]
\centering
\caption{Complete results for Terra. SPL is averaged over all 128 tasks.}
\label{tab:app-all-results}
\vspace{1mm}

\footnotesize
\setlength{\tabcolsep}{2.5pt}
\renewcommand{\arraystretch}{1.08}

\begin{tabularx}{\textwidth}{
@{}
>{\raggedright\arraybackslash}p{0.215\textwidth}
>{\raggedright\arraybackslash}p{0.155\textwidth}
>{\raggedright\arraybackslash}p{0.155\textwidth}
>{\centering\arraybackslash}p{0.095\textwidth}
>{\centering\arraybackslash}p{0.070\textwidth}
>{\centering\arraybackslash}p{0.070\textwidth}
>{\centering\arraybackslash}X
@{}
}
\toprule
\textbf{Cond.}
& \textbf{Scene memory}
& \textbf{Episode memory}
& \textbf{Success}
& \textbf{SR}
& \textbf{OSR}
& \textbf{SPL} \\
\midrule

M0 & None & None
& 54/128 & 42.19 & 46.88 & 0.2640 \\

M1 & None & Image
& 65/128 & 50.78 & 53.91 & 0.3231 \\

M2 & None & Text
& 55/128 & 42.97 & 47.66 & 0.2943 \\

M3 & None & Structured
& 63/128 & 49.22 & 53.13 & 0.3260 \\

\midrule

M4 & 16 images & None
& 66/128 & 51.56 & 57.03 & 0.4040 \\

M5 & Text & None
& 84/128 & 65.63 & 69.53 & 0.5181 \\

M6 & Structured & None
& 80/128 & 62.50 & 63.28 & 0.4514 \\

M7 & Structured & Structured
& 81/128 & 63.28 & 65.63 & 0.4633 \\

\midrule

\textsc{GT\_TEXT} & GT Text & None
& 90/128 & 70.31 & 73.44 & 0.5384 \\

\textsc{GT\_STRUCTURED} & GT Structured & None
& 89/128 & 69.53 & 74.22 & 0.5553 \\

\textsc{GT\_JOINT} & GT Structured & Structured
& 93/128 & 72.66 & 74.22 & 0.5469 \\

\bottomrule
\end{tabularx}
\end{table*}

\subsection{Paired Effects}
\label{app:paired-effects}

\Cref{tab:app-paired-effects} reports each paired SR difference together with
the numbers of tasks that change from failure to success
(F$\rightarrow$S) and from success to failure (S$\rightarrow$F).

\begin{table*}[t]
\centering
\caption{Paired SR effects with the numbers of tasks that change outcome.}
\label{tab:app-paired-effects}
\vspace{1mm}
\footnotesize
\setlength{\tabcolsep}{7pt}
\renewcommand{\arraystretch}{1.08}
\begin{tabularx}{\textwidth}{
@{}>{\raggedright\arraybackslash}X
r
c
r
r@{}
}
\toprule
\textbf{Comparison}
& \textbf{$\Delta$SR (pp)}
& \textbf{95\% scene CI}
& \textbf{F$\rightarrow$S}
& \textbf{S$\rightarrow$F} \\
\midrule

\multicolumn{5}{@{}l}{\textit{Persistent episode memory}} \\[1mm]

M0 $\rightarrow$ M1
& +8.59 & $[+0.78,+16.41]$ & 23 & 12 \\

M0 $\rightarrow$ M2
& +0.78 & $[-7.81,+9.38]$ & 16 & 15 \\

M0 $\rightarrow$ M3
& +7.03 & $[-0.78,+14.84]$ & 19 & 10 \\

M6 $\rightarrow$ M7
& +0.78 & $[-6.25,+8.59]$ & 14 & 13 \\

\midrule
\multicolumn{5}{@{}l}{\textit{Scene memory}} \\[1mm]

M0 $\rightarrow$ M4
& +9.38 & $[-0.78,+19.53]$ & 23 & 11 \\

M0 $\rightarrow$ M5
& +23.44 & $[+13.28,+33.59]$ & 37 & 7 \\

M0 $\rightarrow$ M6
& +20.31 & $[+9.38,+31.25]$ & 37 & 11 \\

\midrule
\multicolumn{5}{@{}l}{\textit{Native $\rightarrow$ GT scene knowledge}} \\[1mm]

M5 $\rightarrow$ \textsc{GT\_TEXT}
& +4.69 & $[-3.12,+12.50]$ & 17 & 11 \\

M6 $\rightarrow$ \textsc{GT\_STRUCTURED}
& +7.03 & $[-1.56,+15.62]$ & 21 & 12 \\

M7 $\rightarrow$ \textsc{GT\_JOINT}
& +9.38 & $[+0.00,+18.75]$ & 24 & 12 \\

\bottomrule
\end{tabularx}
\end{table*}

\subsection{Checkpoint Interventions}
\label{app:ckp-statistics}

\begin{table*}[t]
\centering
\caption{Checkpoint continuations on the 35 GT\_JOINT failures.}
\label{tab:app-ckp-results}
\vspace{1mm}
\footnotesize
\setlength{\tabcolsep}{8pt}
\renewcommand{\arraystretch}{1.08}
\begin{tabularx}{\textwidth}{
@{}l
>{\centering\arraybackslash}X
>{\centering\arraybackslash}X
>{\centering\arraybackslash}X@{}
}
\toprule
\textbf{Condition}
& \textbf{Success}
& \textbf{SR (\%)}
& \textbf{95\% scene CI} \\
\midrule

B0
& 5/35
& 14.29
& $[3.12,26.47]$ \\

Sham
& 5/35
& 14.29
& $[3.12,26.47]$ \\

Targeted
& 15/35
& 42.86
& $[25.71,60.61]$ \\

\bottomrule
\end{tabularx}
\end{table*}

Relative to Sham, Targeted raises SR by 28.57 pp, with ten tasks changing
from failure to success and none in the other direction.

\subsection{ESM}
\label{app:esm-statistics}

On the 35 GT\_JOINT failures, each run starts from the original pose. Frame
completes 10 tasks, TCoT 12, and ESM 22 (\cref{fig:diagnosis-results}c;
paired differences in \cref{tab:app-esm-paired}). Over
all 128 tasks, ESM completes the 22 recovered tasks and 88 of the other 93,
for 110 successes (95\% CI for SR: $[79.69,92.19]$).

\begin{table*}[t]
\centering
\caption{ESM compared with Frame and TCoT on the 35 GT\_JOINT failures.}
\label{tab:app-esm-paired}
\vspace{1mm}
\footnotesize
\setlength{\tabcolsep}{7pt}
\renewcommand{\arraystretch}{1.08}
\begin{tabularx}{\textwidth}{
@{}>{\raggedright\arraybackslash}X
c
c
c
c@{}
}
\toprule
\textbf{Comparison}
& \textbf{$\Delta$SR (pp)}
& \textbf{95\% paired scene CI}
& \textbf{F$\rightarrow$S}
& \textbf{S$\rightarrow$F} \\
\midrule

Frame $\rightarrow$ ESM
& +34.29
& $[+14.71,+54.84]$
& 14
& 2 \\

TCoT $\rightarrow$ ESM
& +28.57
& $[+7.69,+51.35]$
& 14
& 4 \\

\bottomrule
\end{tabularx}
\end{table*}

\subsection{Repeat Evaluation}
\label{app:rerun}

Within each evaluation, every task--condition pair is scored once, and no run
is selected by its outcome. After freezing the ESM configuration, we ran all
128 tasks once more under
ESM, GT\_JOINT, and the conditions of \cref{app:matched-input}
(\cref{tab:app-rerun}). Even at temperature 0, repeated model calls can
return different outputs, so outcomes can differ between runs.

\begin{table}[ht]
\centering
\caption{ESM in the original evaluation and the repeat evaluation. Each $\Delta$SR is relative to GT\_JOINT in the same evaluation (93/128 and 90/128).}
\label{tab:app-rerun}
\small
\begin{tabular}{lcccc}
\toprule
Run & ESM successes & SR (\%) & SPL & $\Delta$SR vs.\ GT\_JOINT [95\% CI] \\
\midrule
Original & 110/128 & 85.94 & 0.612 & +13.28 [+6.25, +21.09] \\
Re-run & 105/128 & 82.03 & 0.640 & +11.72 [+3.91, +20.31] \\
\bottomrule
\end{tabular}
\end{table}

\section{Failure Diagnosis and Checkpoint Interventions}
\label{app:diagnosis}

\subsection{Evidence}
\label{app:diagnosis-evidence}

For each of the 35 GT\_JOINT failures, we examine what the policy could see
and recall (instruction, four views, GT scene knowledge, episode memory, task
state, and feedback), what it reported and chose (current-location belief,
goal belief, rationale, and action), and what the Grounder, claim check, and
executor did. We verify these against simulator pose, GT region and object
identity, and top-down trajectory views.

\subsection{Failure Categories}
\label{app:diagnosis-taxonomy}

Each failure receives one primary category (\cref{tab:app-diagnosis-taxonomy}):
current localization 9, goal localization 3, egocentric correspondence 12,
visual grounding 7, execution 1, claim 2, and episode-memory record error 1.

\begin{table*}[t]
\centering
\caption{Failure categories.}
\label{tab:app-diagnosis-taxonomy}
\vspace{1mm}
\footnotesize
\setlength{\tabcolsep}{4.5pt}
\renewcommand{\arraystretch}{1.08}
\begin{tabularx}{\textwidth}{
@{}>{\raggedright\arraybackslash}p{0.19\textwidth}
>{\raggedright\arraybackslash}p{0.34\textwidth}
>{\raggedright\arraybackslash}X@{}
}
\toprule
\textbf{Attribution}
& \textbf{Operational criterion}
& \textbf{Key distinction} \\
\midrule

Current Localization
& The policy's current place or region belief is inconsistent with
independently verified current-location evidence.
& A mistaken current belief is separated from an incorrectly identified task
goal or an incorrect mapping from a known place to a visible transition. \\

Goal Localization
& The task target or its spatial constraints are mapped to the wrong
remembered place.
& The agent may correctly identify its current location while reasoning about
the wrong destination. \\

Egocentric Correspondence
& Remembered places, connections, or prior experience are incorrectly bound
to a concrete entrance, direction, or local region in the current observation.
& The relevant scene-level relation may already be available; the failure lies
in determining which currently visible transition instantiates it. \\

Visual Grounding
& A currently visible semantic target is misidentified, or the Grounder binds
the requested local target to the wrong image region or physical instance.
& A failed final claim is not automatically assigned here; independent visual
or bounding-box evidence must identify the grounding discrepancy. \\

Execution
& The target is correctly identified, but the movement does not reach it.
& Separated from visual grounding when the target is correctly identified. \\

Claim
& The agent claims completion it has not reached, or does not claim a
completion it has reached, although the local evidence is correct.
& Claims caused by an earlier visual misidentification remain attributed to
the upstream visual failure rather than to the claim interface itself. \\

Episode-memory record error
& A persistent episode-memory record is incorrect or inadequately maintained,
and that stored state is subsequently used by the policy.
& A mistaken belief written into memory during the same erroneous decision is
not sufficient; there must be evidence that a prior persistent record affects
a later decision. \\

\bottomrule
\end{tabularx}
\end{table*}

\subsection{Annotation}
\label{app:diagnosis-annotation}

We first check the policy's current-location and goal beliefs, then compare
its action and rationale with the current views and memory, and finally
inspect grounding, claim, and execution. The selected checkpoint is a
decision at which the error can be verified and corrected; it need not be
the earliest error in the trajectory. Two additional annotators, without seeing
the primary category, independently labeled all 35 cases, and each agreed
with it in 34 (Cohen's $\kappa=0.962$).

\subsection{Checkpoint Interventions}
\label{app:ckp-protocol}

We restore each episode just before its checkpoint and run three
continuations with the same history, observation, configuration, and
remaining budget. B0 continues unaided. Targeted applies one verified
correction through one of three channels: a note added before the decision
(30 cases), for example stating the current place or distinguishing two
visible openings; an edit to the structured episode memory (4 cases); or a
corrected grounding box (1 case). Sham uses the same checkpoint, channel, and
timing without the correction: a neutral description of the view, the same
edit pathway without the corrected content, or the original box. After the
intervention, the original policy controls the rest of the episode, and we
score whether it completes the full task.

\subsection{Outcomes by Category}
\label{app:ckp-by-category}

\begin{table*}[t]
\centering
\caption{Successful continuations by failure category.}
\label{tab:app-ckp-category}
\vspace{1mm}
\footnotesize
\setlength{\tabcolsep}{7pt}
\renewcommand{\arraystretch}{1.08}
\begin{tabularx}{\textwidth}{
@{}>{\raggedright\arraybackslash}X
r
r
r
r@{}
}
\toprule
\textbf{Attribution}
& \textbf{N}
& \textbf{B0}
& \textbf{Sham}
& \textbf{Targeted} \\
\midrule

Current Localization
& 9  & 0/9  & 0/9  & 4/9 \\

Goal Localization
& 3  & 1/3  & 1/3  & 2/3 \\

Egocentric Correspondence
& 12 & 1/12 & 1/12 & 3/12 \\

Visual Grounding
& 7  & 2/7  & 2/7  & 3/7 \\

Execution
& 1  & 0/1  & 0/1  & 1/1 \\

Claim
& 2  & 1/2  & 1/2  & 1/2 \\

Episode-memory record error
& 1  & 0/1  & 0/1  & 1/1 \\

\midrule
\textbf{Total}
& \textbf{35}
& \textbf{5/35}
& \textbf{5/35}
& \textbf{15/35} \\

\bottomrule
\end{tabularx}
\end{table*}

Relative to Sham, Targeted turns ten failures into successes and no successes
into failures. Among the 12 correspondence cases, Targeted completes 3 and
Sham 1; in most of the other nine, the agent again matches a remembered place
to the wrong passage at a later junction.

\section{Experience Skeleton Memory}
\label{app:esm}

ESM uses the same frozen GT scene knowledge as GT\_JOINT and changes how the
agent records and reuses its own experience during the episode.

\paragraph{Route skeleton.} The system compresses the executed trajectory into
nodes and edges. A new position joins an existing node within 1\,m if its
direction of motion lies within $40^\circ$ of that node's axis; consecutive
nodes are connected by a new edge unless an existing path is at most 1.25
times as long. Each decision record, containing the observation, the policy's
place judgment and evidence, and the chosen action, is attached to the node
where the agent stood. A node can hold several decisions, for example when
the agent turns in place or returns.

\begin{figure}[t]
\centering
\includegraphics[width=\linewidth]{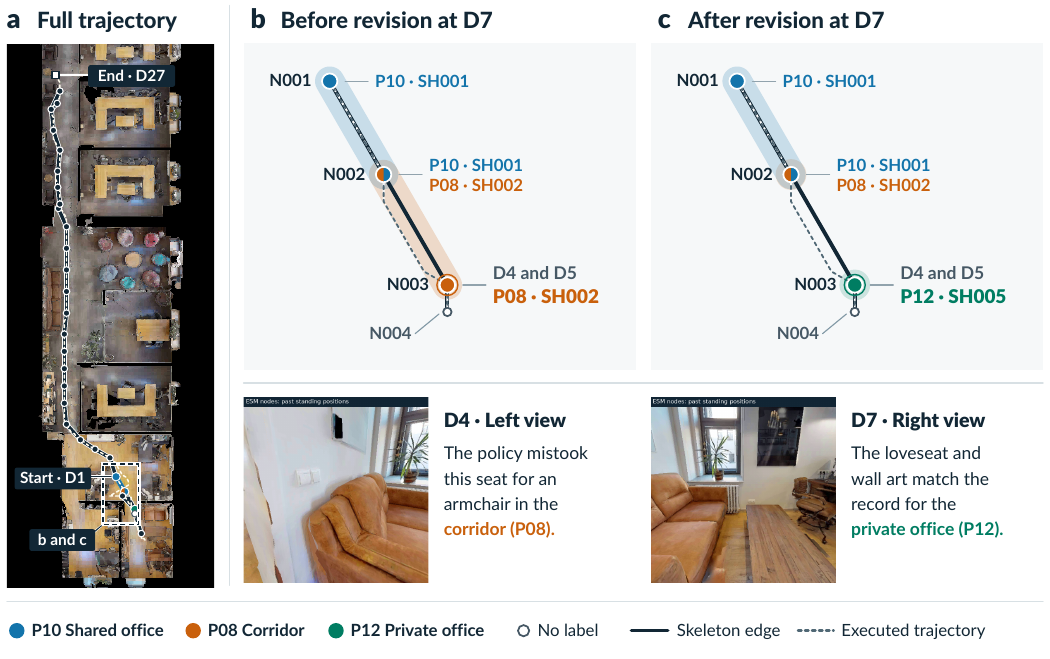}
\caption{\textbf{Revising a place judgment while preserving the route.}
(a) The overhead view shows the full trajectory for reference.
(b--c) At D7, the policy recognizes the private office (P12) and revises its
judgments for D4 and D5 at N003. N003 leaves the corridor region (SH002) and
forms a separate office region (SH005). N002 retains both place labels. The
original observations, trajectory, and skeleton remain unchanged. Place labels
(P) are the policy's judgments; regions (SH) are computed by the system from
connected nodes that share a label.}
\label{fig:app-esm-revision}
\end{figure}

\paragraph{Place judgments and regions.} At each decision, the policy states
where it is and which visible cues support that judgment; when the evidence
is insufficient, it can keep several candidates. When later evidence shows
that an earlier judgment was wrong, the policy can revise the place label of
that decision, while the original observation and trajectory are kept. For
each node, the system collects the place labels that its decisions still
hold. Connected nodes that share a label form a region; a node on a boundary
can belong to two regions, and the same place can have several unconnected
parts (\cref{fig:app-esm-revision}).

\begin{figure}[t]
\centering
\includegraphics[width=\linewidth]{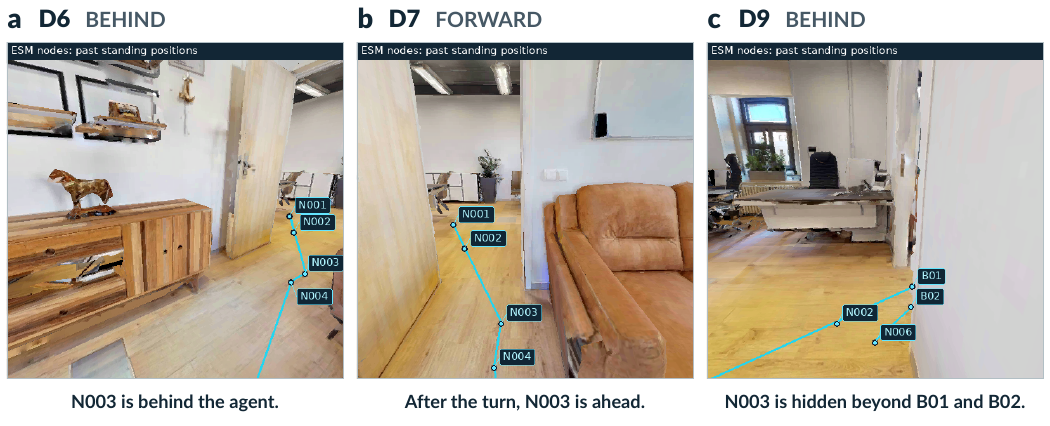}
\caption{\textbf{Following the same route across views.} N003 appears in the
rear view at D6 and in the forward view at D7. At D9, it is occluded. The cyan
segments from N002 and N006 end at B01 and B02, respectively, and both routes
continue toward N003. Boundary identifiers are local to each view.}
\label{fig:app-esm-views}
\end{figure}

\paragraph{Route in the current view.} Using pose, camera calibration, and
depth, the system projects the skeleton into the current four views and
checks visibility against the depth image. It marks visited nodes, visible
route segments, and the points where the route continues out of sight. The
policy sees these marks and the decision history, not coordinates or camera
parameters. It judges how thoroughly each direction has been explored and,
when it returns along a visited route, states why. \Cref{fig:app-esm-views}
shows the same part of the route as the agent turns and moves on.

\paragraph{Update cycle.} After the policy chooses a target, the shared
Grounder and executor carry it out, and the system adds the executed
trajectory to the skeleton for the next decision. In simulation, poses come
from the simulator; on the physical robot, from LiDAR odometry.

\section{Further Validation of ESM}
\label{app:additional}

Unless noted, the 128-task results in this section come from the repeat
evaluation (\cref{app:rerun}), in which ESM completes 105 tasks and GT\_JOINT
90.

\subsection{Same Geometric Inputs and Ablations}
\label{app:matched-input}

We keep pose, depth, and camera inputs identical and change only how they are
organized into memory. We re-implement Mem2Ego~\citep{zhang2025mem2ego} from
its paper, with everything else identical to ESM, and remove ESM components
one at a time, plus aggregation and revision together: aggregation (merging revisited positions into skeleton nodes),
revision (correcting earlier place judgments), and revisit reasoning
(judging which directions have been explored and justifying returns).
Observation-point memory and aggregation make up the route skeleton of
\cref{sec:esm}, revision corresponds to revisable place judgments, and
revisit reasoning belongs to the route-in-view component.
\Cref{tab:app-ablation} reports the results, \cref{tab:app-ablation-family}
breaks them down by task family, and \cref{tab:app-mem2ego-mech} summarizes
how the two memories differ; \cref{tab:memory-failures} gives the failure
categories of each system. With the same poses, ESM without aggregation and
revision (73.44\%) is 3.13 pp above GT\_JOINT (70.31\%), whose memory uses no
pose, and Mem2Ego reaches the same SR as GT\_JOINT.

\begin{table}[ht]
\centering
\caption{Same pose, depth, and camera inputs, different memory organization (128 tasks, repeat evaluation). GT\_JOINT's memory uses no geometric input; -- marks components that do not apply to Mem2Ego's design.}
\label{tab:app-ablation}
\small
\setlength{\tabcolsep}{3.5pt}
\resizebox{\linewidth}{!}{%
\begin{tabular}{lcccccccc}
\toprule
Condition & Geometry in memory & Obs.-point & Aggr. & Revision & Revisit & SR (\%) & SPL & $\Delta$SR vs.\ ESM [95\% CI] \\
\midrule
ESM & \checkmark & \checkmark & \checkmark & \checkmark & \checkmark & \textbf{82.03} & \textbf{0.640} & -- \\
w/o revisit reasoning & \checkmark & \checkmark & \checkmark & \checkmark & $\times$ & 77.34 & 0.598 & $-$4.69 [$-$14.84, +5.47] \\
w/o revision & \checkmark & \checkmark & \checkmark & $\times$ & \checkmark & 78.12 & 0.619 & $-$3.91 [$-$12.50, +4.69] \\
w/o aggregation & \checkmark & \checkmark & $\times$ & \checkmark & \checkmark & 75.00 & 0.573 & $-$7.03 [$-$17.19, +3.12] \\
w/o aggregation and revision & \checkmark & \checkmark & $\times$ & $\times$ & \checkmark & 73.44 & 0.545 & $-$8.59 [$-$17.97, +0.78] \\
Mem2Ego & \checkmark & -- & -- & -- & -- & 70.31 & 0.518 & $-$11.72 [$-$20.31, $-$3.12] \\
GT\_JOINT & $\times$ & $\times$ & $\times$ & $\times$ & $\times$ & 70.31 & 0.549 & $-$11.72 [$-$20.31, $-$3.91] \\
\bottomrule
\end{tabular}}
\end{table}

\begin{table}[ht]
\centering
\caption{SR (\%) / SPL by task family for the same-input conditions (number of tasks in parentheses).}
\label{tab:app-ablation-family}
\small
\resizebox{\linewidth}{!}{%
\begin{tabular}{lcccc}
\toprule
Condition & Direct (37) & Disambiguation (42) & Search \& coll.\ (31) & Multi-stage (18) \\
\midrule
ESM & 81.08 / 0.647 & 85.71 / 0.657 & 74.19 / 0.617 & 88.89 / 0.625 \\
w/o revisit reasoning & 78.38 / 0.588 & 76.19 / 0.599 & 77.42 / 0.609 & 77.78 / 0.600 \\
w/o revision & 81.08 / 0.622 & 76.19 / 0.631 & 74.19 / 0.611 & 83.33 / 0.599 \\
w/o aggregation & 75.68 / 0.572 & 73.81 / 0.581 & 70.97 / 0.561 & 83.33 / 0.580 \\
w/o aggregation and revision & 72.97 / 0.548 & 73.81 / 0.558 & 77.42 / 0.539 & 66.67 / 0.521 \\
Mem2Ego & 75.68 / 0.566 & 66.67 / 0.515 & 77.42 / 0.547 & 55.56 / 0.378 \\
GT\_JOINT & 72.97 / 0.628 & 78.57 / 0.560 & 67.74 / 0.536 & 50.00 / 0.383 \\
\bottomrule
\end{tabular}}
\end{table}

\begin{table}[ht]
\centering
\caption{Memory mechanisms of Mem2Ego and ESM.}
\label{tab:app-mem2ego-mech}
\small
\begin{tabularx}{\linewidth}{lXX}
\toprule
Component & Mem2Ego & ESM \\
\midrule
What is recorded & descriptions of distant candidates & observations where the agent stood \\
Egocentric mapping & candidates and visited positions (without what was seen) & past observation points with what was seen \\
Spatial aggregation & landmarks kept separate & revisited places merged into nodes \\
Correction & unchanged once written & wrong labels can be fixed \\
\bottomrule
\end{tabularx}
\end{table}

\subsection{New Scenes, a Second Policy, and GOAT-Bench}
\label{app:frozen-eval}

With the design frozen, we evaluate ESM on 64 tasks in 32 HM3D scenes
disjoint from the original 64, built with the same pipeline and fixed before
any ESM run, using Terra and Luna. On GOAT-Bench~\citep{khanna2024goat}, we
use 8 val-unseen scenes and 16 episodes (119
subtasks), where success means stopping within 1\,m of the goal.
Confidence intervals resample scenes as in \cref{app:bootstrap}. Results
appear in \cref{tab:esm-fullset}. On GOAT-Bench, the memory conditions keep
the SCOPE ordering (M0 $<$ M7 $<$ GT\_JOINT), and ESM exceeds Mem2Ego by
14.29 pp (paired 95\% CI $[+6.72,+21.88]$; \cref{tab:app-goat}).

\begin{table}[ht]
\centering
\caption{GOAT-Bench (119 subtasks). The last three columns give SR by goal type (number of subtasks in parentheses).}
\label{tab:app-goat}
\small
\setlength{\tabcolsep}{3.2pt}
\resizebox{\linewidth}{!}{%
\begin{tabular}{lcccccccc}
\toprule
Condition & Scene mem. & Episode mem. & SR (\%) & SPL & $\Delta$SR vs.\ GT\_JOINT [95\% CI] & Category (44) & Language (40) & Image (35) \\
\midrule
GT\_JOINT & GT struct. & struct. & 67.23 & 0.563 & -- & 72.73 & 55.00 & 74.29 \\
M0 & none & none & 57.98 & 0.429 & $-$9.24 [$-$24.14, +5.17] & 68.18 & 42.50 & 62.86 \\
M7 & native struct. & struct. & 63.87 & 0.484 & $-$3.36 [$-$18.49, +11.11] & 72.73 & 45.00 & 74.29 \\
Mem2Ego & GT struct. & Mem2Ego & 61.34 & 0.463 & $-$5.88 [$-$18.40, +7.96] & 70.45 & 47.50 & 65.71 \\
ESM & GT struct. & ESM & \textbf{75.63} & \textbf{0.583} & +8.40 [+1.56, +17.39] & \textbf{84.09} & \textbf{65.00} & \textbf{77.14} \\
\bottomrule
\end{tabular}}
\end{table}

\subsection{Pose Error}
\label{app:pose-noise}

We perturb only the poses ESM reads. Drift adds noise with standard
deviation $\sigma$ to the translation and heading of each low-level action,
so error accumulates with distance. Visual odometry uses RGB-D ORB features
with PnP. ATE is the absolute trajectory error. ESM's SR declines as pose
error grows (\cref{tab:app-pose-noise}).

\begin{table}[ht]
\centering
\caption{ESM with different pose sources (128 tasks, repeat evaluation).}
\label{tab:app-pose-noise}
\small
\resizebox{\linewidth}{!}{%
\begin{tabular}{lccccc}
\toprule
Condition & Drift $\sigma$ (transl.\ / heading) & ATE (m) & SR (\%) & SPL & $\Delta$SR vs.\ GT\_JOINT [95\% CI] \\
\midrule
GT\_JOINT (no geometry in memory) & -- & -- & 70.31 & 0.549 & -- \\
ESM, simulator pose & 0 / 0 & 0 & 82.03 & 0.640 & +11.72 [+3.91, +20.31] \\
ESM, low drift & 0.005\,m / 0.1$^\circ$ & 0.08 & 80.47 & 0.627 & +10.16 [$-$0.78, +21.09] \\
ESM, medium drift & 0.020\,m / 0.5$^\circ$ & 0.28 & 77.34 & 0.600 & +7.03 [$-$2.34, +16.41] \\
ESM, high drift & 0.050\,m / 1.5$^\circ$ & 0.55 & 74.22 & 0.572 & +3.91 [$-$6.25, +14.06] \\
ESM, visual odometry & -- & 0.34 & 75.78 & 0.576 & +5.47 [$-$5.47, +16.41] \\
\bottomrule
\end{tabular}}
\end{table}

\subsection{Physical Robot}
\label{app:robot}

We run 20 tasks on a DEEP Robotics Lynx M20 in two indoor environments, ten
each: an office floor (corridor, 4 offices, 3 meeting rooms, pantry, and
restroom) and a warehouse with a showroom (corridor, 3 storerooms, showroom,
mailroom, and restroom). Poses come from LiDAR odometry, and scene memory
comes from a pre-task walkthrough. Four RGB-D cameras provide the four views
and depth, and the executor is ROS~2 Nav2 with an MPPI controller. The
baseline uses structured episode memory with the same scene memory, start
poses, and executor. A human verifies each claimed result.

\begin{figure}[ht]
\centering
\includegraphics[width=\textwidth]{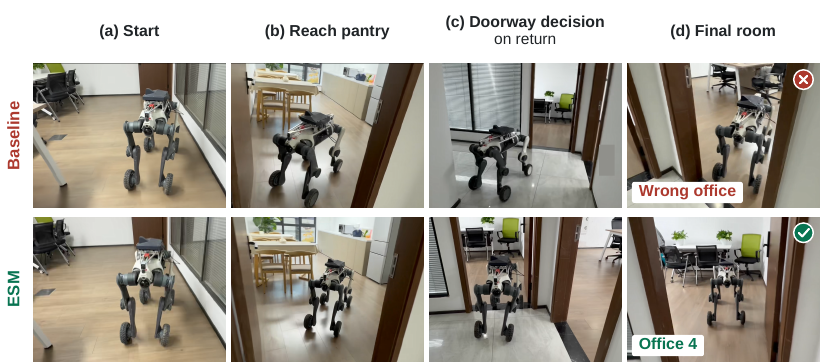}
\caption{\textbf{A round trip on the physical robot} (office 4 $\rightarrow$ pantry $\rightarrow$ office 4), third-person views of the two runs. Both start from the same pose with the same walkthrough memory, LiDAR odometry, and executor, and both reach the pantry. On the way back, the baseline (top) cannot tell the similar offices apart and enters office 3. With ESM (bottom), the robot returns to office 4.}
\label{fig:robot-roundtrip}
\end{figure}

ESM completes 12 tasks and the baseline 8; 7 succeed with both, 5 only with
ESM, and 1 only with the baseline (\cref{tab:app-robot}). ESM's net
gains come from round trips, collection, and room-by-room checks, which
require remembering where the robot has been. \Cref{fig:robot-roundtrip}
shows a round trip that only ESM completes.

\begin{table}[ht]
\centering
\caption{Physical-robot results by task type (successful tasks).}
\label{tab:app-robot}
\small
\begin{tabular}{llccc}
\toprule
Task type & Example task & Tasks & Baseline & ESM \\
\midrule
Unique-target search & Find the only white canvas bag & 6 & 5 & 5 \\
Round trip & Office 1 $\rightarrow$ meeting room 3 $\rightarrow$ office 1 & 4 & 1 & \textbf{3} \\
Collect all instances & Find 2 different hand trucks & 6 & 1 & \textbf{2} \\
Room-by-room check & Find which of 4 offices has a filing cabinet & 2 & 0 & \textbf{1} \\
Traversal & Visit each of the 3 storerooms at least once & 2 & 1 & 1 \\
\midrule
Total & & 20 & 8 & \textbf{12} \\
\bottomrule
\end{tabular}
\end{table}

\section{Spatial Cue Experiment}
\label{app:cue-details}

\paragraph{Conditions.} The scene graph is the textual GT scene knowledge of
\cref{sec:gt-memory}, with the position and appearance of each exit added.
The current-room cue names the room the agent occupies. Exit cues give the
room each exit leads to, mark exits visible in the current views, and give a
coarse straight-line direction to exits out of view. The full set adds local
path guidance toward out-of-view exits, computed on the navmesh and marked
where the path leaves the view, together with the way the agent entered the
current room and the episode's starting point. We report Terra with the
current room and with exit cues added (\cref{sec:exit-cues}), and Luna,
Terra, and Sol with the scene graph alone and with the full set
(\cref{sec:cue-policies}).

\paragraph{Statistics.} Each condition runs all 128 tasks twice. SR is
computed over the 256 episodes. Confidence intervals resample the 64 scenes
10,000 times and keep both runs of each task together.

\paragraph{Route efficiency.} We take SPL as computed by the evaluator and
keep the tasks completed in all four runs (two per condition): 82 tasks in 55
scenes for Terra and 110 tasks in 63 scenes for Sol. For each task we average
the two runs per condition and resample scenes as above. Route lengths in the
microwave example sum the horizontal displacement between consecutive trajectory samples.

\end{document}